\pdfoutput=1
\documentclass[10pt]{njulink}
\usepackage{xspace}
\definecolor{tableHeader}{HTML}{E8EFF5}
\definecolor{tableGroup}{HTML}{F1F3F5}
\definecolor{tableOurs}{HTML}{E5F3F1}
\definecolor{tableAccent}{HTML}{245D69}
\newcommand{\method}{StableVG\xspace}
\let\StableOriginalFigure\figure
\renewcommand{\figure}[1][]{%
  \StableOriginalFigure[#1]%
  \let\StableOriginalGraphic\includegraphics
  \renewcommand{\includegraphics}[2][]{\StableOriginalGraphic[width=0.64\textwidth]{##2}}}
\newenvironment{fullfigure}[1][]{\StableOriginalFigure[#1]}{\endfigure}
\let\StableOriginalTable\table
\renewcommand{\table}[1][]{\StableOriginalTable[#1]\setlength{\columnwidth}{0.80\textwidth}}
\setcitestyle{numbers,sort&compress}
\njulinksetup{short-title={StableVG: Maintaining Language--Target Correspondence for Robust Remote Sensing Visual Grounding}}
\fancypagestyle{stablefirst}{\fancyhead{}\renewcommand{\headrulewidth}{0pt}\fancyfoot[L]{\footnotesize\textsuperscript{*}Corresponding author.}}
\definecolor{StableVGTitle}{HTML}{007F89}
\newcommand{\StableVGWord}{\textcolor{StableVGTitle!65!LinkNavy}{S}\textcolor{StableVGTitle!70!LinkNavy}{t}\textcolor{StableVGTitle!75!LinkNavy}{a}\textcolor{StableVGTitle!80!LinkNavy}{b}\textcolor{StableVGTitle!85!LinkNavy}{l}\textcolor{StableVGTitle!90!LinkNavy}{e}\textcolor{StableVGTitle!95!LinkNavy}{V}\textcolor{StableVGTitle}{G}}
\title{\texorpdfstring{\StableVGWord}{StableVG}: Maintaining Language--Target Correspondence for Robust Remote Sensing Visual Grounding}
\author[1]{Yu Wan}\author[1]{Zaiyan Zhang}\author[1,2,*]{Jie Li}\author[3]{Liupeng Lin}\author[1]{Shaowei Shi}\author[5]{Yi Xiao}\author[1]{Rui Yu}\author[4]{Yao Zhang}\author[1]{Qiangqiang Yuan}
\affiliation[1]{SGG, Wuhan University}\affiliation[2]{Hubei Luojia Laboratory}\affiliation[3]{SRES, Wuhan University}
\gappto\affiliationlist{\\}
\affiliation[4]{LIESMARS, Wuhan University}\affiliation[5]{CSAI, Zhengzhou University}
\correspondence{\email{2024282140091@whu.edu.cn}, \email{jili89@sgg.whu.edu.cn}}
\metadata{\raisebox{-0.5\height}{\faGithub}\enspace\href{https://github.com/KIKYOUWY/StableVG}{\raisebox{-0.5\height}{\texttt{Code}}}}
\abstract{\begingroup\renewenvironment{abstract}{}{}\begin{abstract}
Remote sensing visual grounding localizes an object specified by attributes, location, or contextual relations in a natural-language description.
However, imaging modalities, description detail, and observation conditions alter the evidence used to identify a target, making language--target correspondence difficult to maintain.
To this end, we introduce StableVG, an adaptation framework designed to maintain this correspondence through feature adaptation and prediction constraints.
The physics-inspired mixture of experts (PI-MoE) combines shared features with modality-specific cues from optical, SAR, and infrared imagery.
The target-indexed memory associates localization predictions across three description levels and provides historical references for target identity.
To regularize sensitivity to appearance changes, we perturb the statistics of the adapted visual features and attenuate the perturbations at locations sensitive to the target's text-conditioned score.
The perturbed predictions are constrained by both clean predictions and cross-description memory, linking robustness training to the same target references used for language consistency.
Meanwhile we construct TriS-RSVG (Tri-Axis Stability Benchmark for Remote Sensing Visual Grounding), a ship-focused benchmark, and evaluate StableVG in 36 settings spanning three modalities, three description levels, and clean or modality-specific degraded conditions.
On GroundingDINO, StableVG updates 1.54 million parameters and achieves 41.69\% mIoU, averaged equally over the 36 settings, exceeding LoRA by 11.43 percentage points.
The code will be released at \url{https://github.com/KIKYOUWY/StableVG}.
\par
\end{abstract}
\endgroup}
\begin{document}
\maketitle\thispagestyle{stablefirst}
\section{Introduction}
\label{sec:introduction}
Remote sensing visual grounding (RSVG) localizes a specific object in an image from a natural-language description~\cite{sun2022rsvg,zhan2023rsvg}.
Descriptions specify attributes, location, and contextual relations to distinguish the referred target from other objects in the same image~\cite{vgrss2025,review2025}.
However reliable grounding must preserve language--target correspondence as visual evidence and descriptions change.

\begin{figure*}[!t]
    \centering
    \includegraphics[width=\textwidth]{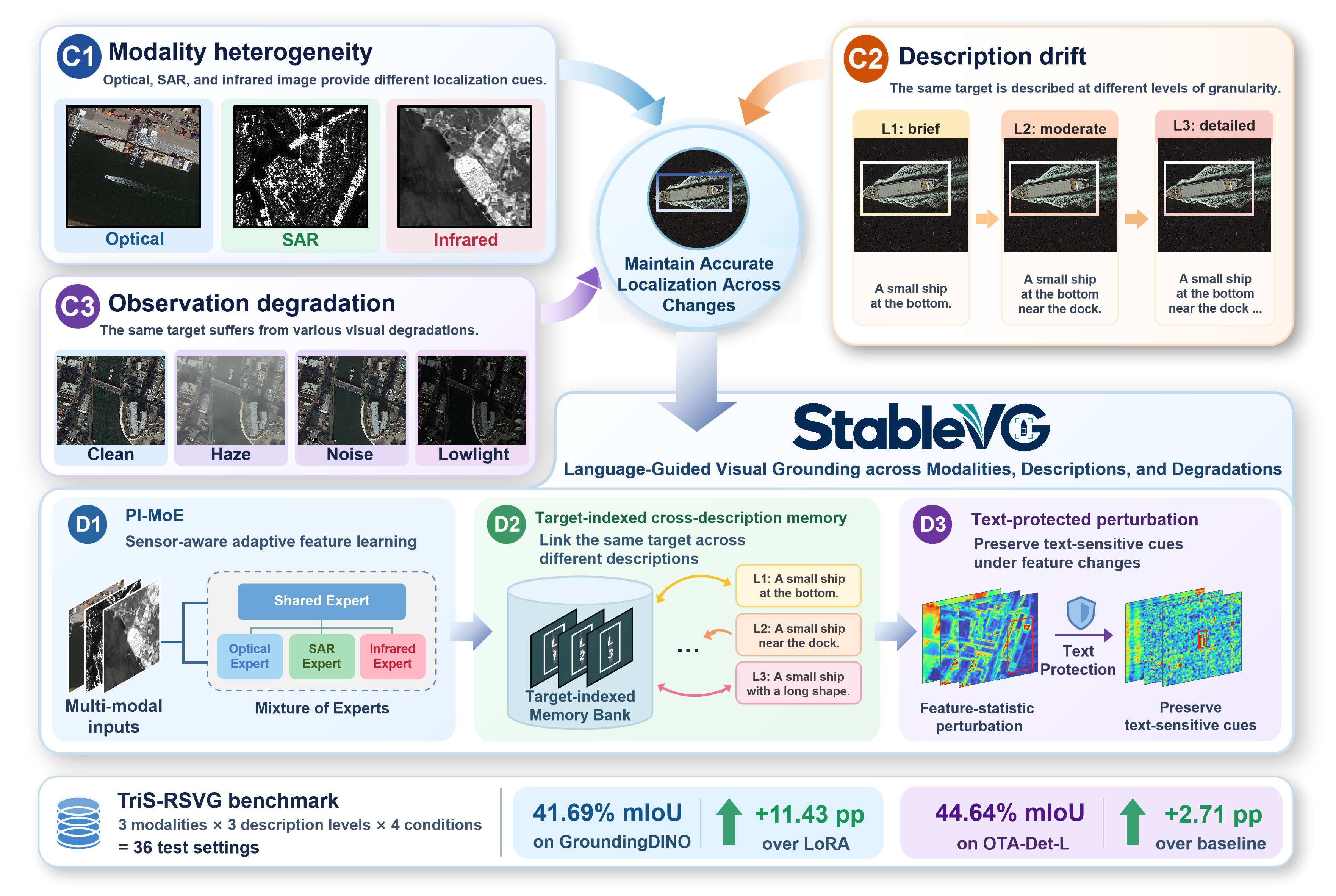}
    \caption{Overview of StableVG: three challenges and corresponding designs, together with the TriS-RSVG benchmark and overall mIoU improvements.}
    \label{fig:teaser}
\end{figure*}

Three challenges make this correspondence difficult to maintain.
First, optical texture, SAR scattering, and infrared thermal patterns provide different localization cues, motivating shared and sensor-specific representations~\cite{cfipt2026,skysenseo2025,liu2026geoseg} (Fig.~\ref{fig:teaser} C1).
Second, increasingly detailed descriptions introduce attributes and contextual relations for the same target (Fig.~\ref{fig:teaser} C2).
Third, noise, low illumination, and sensor-specific interference weaken the visual evidence supporting these descriptions~\cite{zhang2026ecrformer,zhang2025multi,wan2026tdre,yang2026iegc} (Fig.~\ref{fig:teaser} C3).

Existing methods offer relevant designs for these three challenges.
For modality differences, shared and modality-specific updates provide a basis for organizing heterogeneous features~\cite{imod2026}, motivating adaptation to optical, SAR, and infrared cues.
For description changes, vision--language interaction methods align text with image features~\cite{groundingdino2024,efficientdino2025,lgformer2025,textinjected2026,luo2026cross}, but supervision of individual image--text pairs does not explicitly enforce consistent localization across different descriptions of the same target.
For observation degradation, existing approaches improve robustness through degradation-based data augmentation or feature adaptation with frequency priors~\cite{nightadapter2025,adadcp2025}, reducing sensitivity to changes in illumination and image appearance. Among these approaches, methods that rely on paired clear--degraded supervision require substantial paired training data, as in joint dehazing and object detection~\cite{wan2025collaboration}.
Building on these designs, we investigate how to jointly adapt modality-specific features, constrain predictions across descriptions, and improve localization under degraded conditions.

To this end, we propose StableVG, a framework with three corresponding designs for remote sensing visual grounding across imaging modalities, description levels, and observation conditions.
To accommodate differences in imaging cues, we design the physics-inspired mixture of experts (PI-MoE), which adaptively combines shared features with optical structure, SAR scattering statistics, and infrared contrast features to retain common target cues while adapting modality-specific representations (Fig.~\ref{fig:teaser} D1).
To reduce localization drift as descriptions become more detailed, we introduce a target-indexed cross-description memory that retrieves historical predictions for the same annotated target and constrains the current prediction against them, encouraging consistent localization across description levels (Fig.~\ref{fig:teaser} D2).
To improve robustness to appearance changes using only clean training images, we develop text-protected statistical perturbation that shifts feature means and standard deviations while attenuating changes at locations with large text-conditioned score gradients; agreement with clean predictions and cross-description references is encouraged to train for consistent localization under feature changes (Fig.~\ref{fig:teaser} D3).

To comprehensively evaluate StableVG, we construct TriS-RSVG (Tri-Axis Stability Benchmark for Remote Sensing Visual Grounding), a benchmark covering optical, SAR, and infrared imagery, three description levels, and four test conditions per modality: clean imagery and three modality-specific degradations.
These combinations yield 36 test settings.
StableVG improves overall mIoU from 30.26\% to 41.69\% over LoRA on GroundingDINO and from 41.93\% to 44.64\% over the OTA-Det-L baseline.
In summary, the main contributions of this work are as follows:
\begin{itemize}
    \item We propose StableVG, a unified adaptation framework for remote sensing visual grounding across optical, SAR, and infrared imagery. To accommodate heterogeneous imaging cues, we design PI-MoE with automatic routing that combines shared representations with modality-specific feature processing.
    \item We introduce a target-indexed cross-description memory to address localization drift as descriptions of the same target become more detailed. By associating historical predictions through annotated target identity rather than query index, the memory provides consistent references for boxes, query features, scores, and text embeddings across description levels.
    \item We develop text-protected statistical perturbation to train for consistent localization under feature changes using only clean images. It perturbs feature statistics while attenuating changes at locations sensitive to the target's text-conditioned score, and constrains perturbed predictions with clean predictions and cross-description memory to preserve language--target correspondence.
    \item We construct TriS-RSVG, a benchmark spanning three imaging modalities, three description levels, and four test conditions per modality, yielding 36 test settings. Evaluations show that StableVG improves overall mIoU by 11.43\% and 2.71\% over the LoRA baseline on GroundingDINO and the OTA-Det-L baseline, respectively.
\end{itemize}

\section{Related Work}
\label{sec:related_work}
\subsection{Remote Sensing Visual Grounding}

Remote sensing visual grounding localizes language-specified targets amid scale variation, dense objects, and complex spatial context~\cite{sun2022rsvg,zhan2023rsvg,review2025,zhang2026skydet}.
Building on Transformer-based grounding and language-conditioned detection~\cite{transvg2021,groundingdino2024}, RSVG methods improve fusion and label assignment~\cite{efficientdino2025}, language-guided multi-scale features~\cite{lgformer2025}, directional semantics and sparse decoding~\cite{direction2025,modalityguide2025,csd2025}, and hierarchical alignment~\cite{hierattention2025,tvimfan2025}.
Recent work explores ship grounding~\cite{vgrss2025}, composed queries~\cite{composed2026}, visual prompting, causal priors, MLLM reasoning, and training-free open-vocabulary grounding~\cite{vispro2026,causal2026,deepgrounder2026,zeroov2026}, alongside text-conditioned object discrimination~\cite{textinjected2026} and feature refinement~\cite{hiermod2026,dynamicrefine2026}.
StableVG integrates sensor-aware adaptation with target-indexed constraints to encourage consistent localization across descriptions and perturbed features.

\subsection{Parameter-Efficient Adaptation}

Parameter-efficient adaptation uses adapters, low-rank updates, and prompts~\cite{houlsby2019,lora2022,vpt2022,adaptformer2022}, with advances in cross-modal prompt learning~\cite{maple2023,hcpl2025} and rank or spectral adaptation~\cite{kradapter2025,s2ft2026}.
Remote sensing extensions explore efficient grounding, CLIP transfer~\cite{adaptground2025,transferclip2025}, embedding deflection, and multisource prompting~\cite{geoadapt2025,cfipt2026}.
Conditional methods allocate capacity through routed experts~\cite{spmtrack2025,zhang2026coreuir}, shared and modality-specific updates, or local adapters~\cite{imod2026,localized2025}; others address retrieval discrepancies, category confusion, and detection semantics~\cite{discovla2025,capt2026,semaug2026}, or use frequency priors for adverse conditions~\cite{nightadapter2025,adadcp2025}.
StableVG combines sensor-inspired experts through visual modality predictions and a text-conditioned shared gate, and uses target memory and protected perturbation to encourage consistent localization across descriptions and feature changes.

\section{Method}
\label{sec:method}
\begin{figure*}[t]
    \centering
    \includegraphics[width=\textwidth]{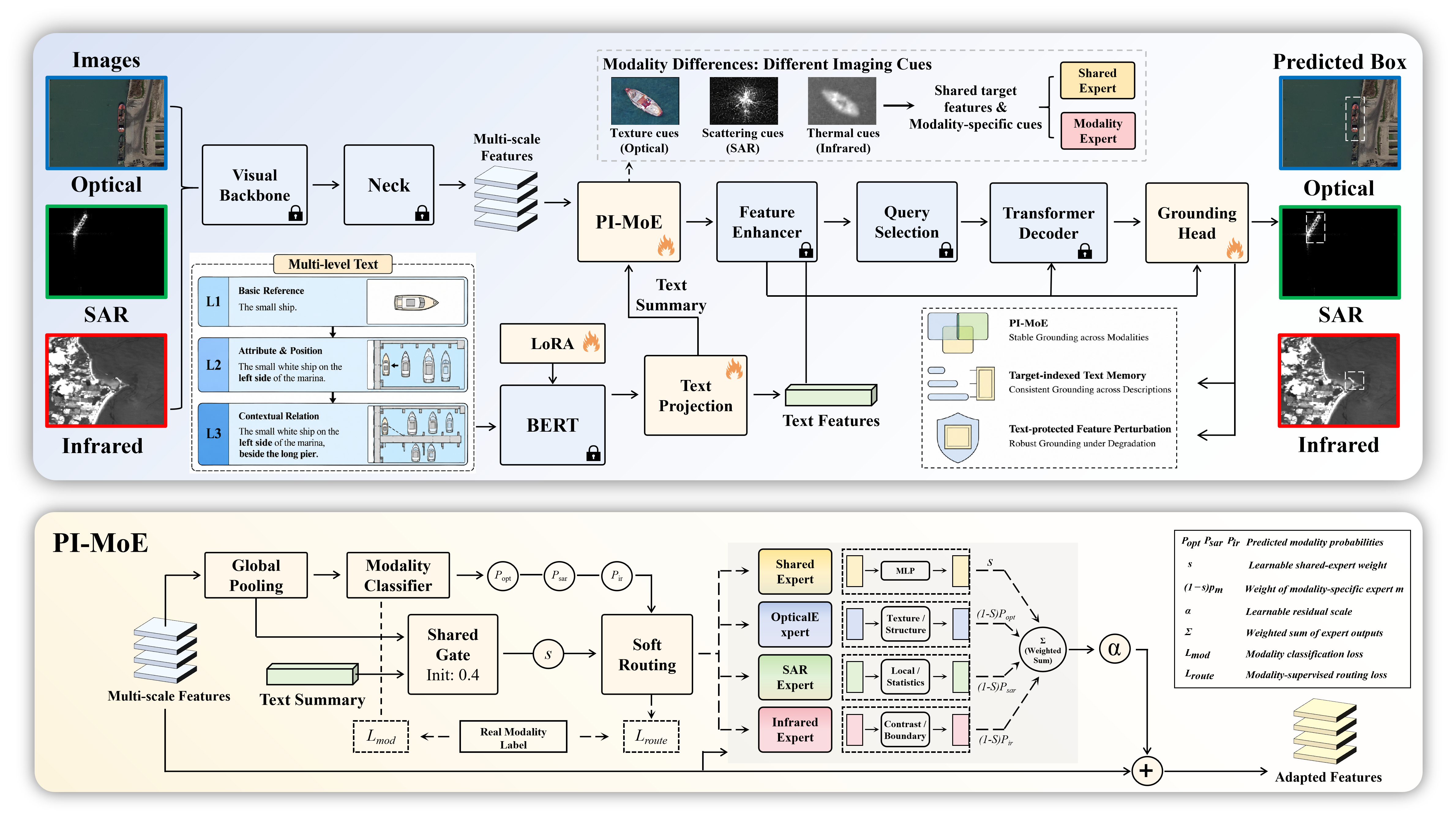}
    \caption{Overall framework of StableVG and architecture of PI-MoE.}
    \label{fig:framework}
\end{figure*}
\subsection{Overall Framework}
\label{sec:overview}
To address unstable localization caused by modality differences, description changes, and degraded observations, we propose StableVG, a unified adaptation framework for remote sensing visual grounding.
StableVG builds on GroundingDINO~\cite{groundingdino2024} with three components: PI-MoE, target-indexed cross-description memory, and text-protected statistical perturbation.

Given an image $I$ and a referring description $t$, the frozen visual backbone and neck produce four feature scales, flattened into visual tokens $F$ with $C$ channels.
The language encoder and trainable projection produce text tokens $T$ with the same channel dimension.
PI-MoE adapts $F$ before the multimodal feature enhancer.
The enhanced visual and text memories then support language-guided query selection, cross-modal decoding, and target box prediction.
During training, we freeze the visual backbone, neck, and original multimodal encoder and decoder, and update LoRA~\cite{lora2022} parameters in the BERT query/value projections together with the text projection, grounding head, and PI-MoE.

\subsection{PI-MoE Modality Adaptation}
\label{sec:physics}
Optical, SAR, and infrared images encode target evidence through different texture, scattering, and thermal cues.
A common feature transformation alone may overlook these differences, whereas independent modality-specific transformations may discard useful shared structure.
As shown in the lower panel of Fig.~\ref{fig:framework}, we combine a shared expert with three PI-MoE private experts and learn their mixture from the input, retaining common target cues while adapting modality-specific features.

\noindent\textbf{Shared and private experts.}
A shared expert $E_0$ uses layer normalization and a two-layer bottleneck MLP with GELU and dropout.
The modality-specific expert transformation takes the following form:
\begin{equation}
 E_m(F)=U\bigl(\operatorname{concat}_{\ell}\Phi_m(X_\ell)\bigr).
\end{equation}
where $m\in\{\mathrm{o},\mathrm{s},\mathrm{i}\}$ indexes modalities and $X_\ell$ is scale $\ell$ after layer normalization and bottleneck projection of $F$. $D$ and $U$ project to and from the bottleneck, respectively. The four scale outputs are flattened and concatenated; each private expert shares parameters across scales.

\noindent\textbf{Optical texture and structure.}
For optical imagery, the feature operator is:
\begin{equation}
 \Phi_{\mathrm{o}}(X)=g\odot K_3(X-A_5X)
 +(1-g)\odot H(X)+\beta A_5X,
\end{equation}
where $H(X)=\mathrm{GELU}(K_{1\times3}X+K_{3\times1}X)$.
A sigmoid MLP predicts channel gate $g$ from spatial means and standard deviations; $\beta$ is learned and initialized to 0.1.
$A_5$ is stride-one $5\times5$ average pooling; $K_3$, $K_{1\times3}$, and $K_{3\times1}$ are learned depthwise convolutions of the indicated sizes; $\odot$ is broadcast multiplication.

\noindent\textbf{SAR statistics and orientation.}
SAR features are computed as:
\begin{equation}
 \begin{aligned}
 S&=\mathrm{GELU}\!\left(W_s[Z,\mu_Z,\sigma_Z,R_Z,V_Z]\right),\\
 \Phi_{\mathrm{s}}(X)&=g_s\odot S+(1-g_s)\odot D_Z.
 \end{aligned}
\end{equation}
where $Z=\log(\mathrm{softplus}(X)+10^{-6})$, and $\mu_Z,\sigma_Z$ are its $5\times5$ local mean and standard deviation. $R_Z$ is the standardized local residual, and $V_Z$ is the stabilized ratio of $\sigma_Z$ to $|\mu_Z|$. Brackets concatenate channels; $W_s$ is a $1\times1$ convolution. $D_Z$ fuses $1\times5$ and $5\times1$ depthwise responses using softmax weights from pooled $Z$. A sigmoid gate $g_s$, computed from $S$ and $D_Z$, weights both features spatially and channel-wise.

\noindent\textbf{Infrared regions and boundaries.}
The infrared feature is obtained by fusing regional and boundary responses as follows:
\begin{equation}
 \Phi_{\mathrm{i}}(X)=a\odot B+(1-a)\odot R.
\end{equation}
where $R$ fuses $3\times3$ and $7\times7$ depthwise responses using softmax weights from pooled $X$, and $B=\mathrm{GELU}(W_b[X-A_5X,C_X])$ is the boundary feature. $W_b$ is a $1\times1$ convolution, and $C_X$ is the local residual normalized by its pooled root-mean-square magnitude. Spatial gate $a$ applies a $1\times1$ convolution and sigmoid to the channel mean, channel maximum, and channel mean of $|C_X|$.

\noindent\textbf{Automatic routing.}
A visual classifier predicts the modality distribution $p=\mathrm{softmax}(h(\langle F\rangle))$, where $\langle\cdot\rangle$ averages valid tokens and $h$ consists of layer normalization and a linear classifier.
A separate sigmoid MLP predicts the shared proportion $s$ from normalized visual and text summaries; the visual summary also includes positional encoding.
We obtain the expert weights and adapted feature as follows:
\begin{equation}
 \begin{aligned}
 w_0&=s,\qquad w_m=(1-s)p_m,\\
 \Delta F&=w_0E_0(F)+\sum_m w_mE_m(F),\\
 F^a&=F+\alpha\Delta F.
 \end{aligned}
 \label{eq:routing}
\end{equation}
where $w_0,w_m$ weight shared/private experts, $p_m$ is the probability of modality $m\in\{\mathrm{o},\mathrm{s},\mathrm{i}\}$, and $\Delta F$ is the fused residual. $F^a$ is the adapted feature; $s$ and learnable scale $\alpha$ start at 0.4 and 0.1.
During training, the routing loss is:
\begin{equation}
 \mathcal{L}_{\mathrm{route}}=-0.4\log w_0-0.6\log w_y.
 \label{eq:route_loss}
\end{equation}
where $w_y$ is the weight assigned to the private expert for the ground-truth modality $y$. The 0.4/0.6 targets balance the shared and private experts, and the loss is averaged over the batch.
The other PI-MoE component losses are given by:
\begin{equation}
\begin{aligned}
\mathcal{L}_{\mathrm{mod}}&=\operatorname{CE}(p,y),\\
\mathcal{L}_{\mathrm{shared}}&=1-\cos(\hat e_0,\mu_0),\\
\mathcal{L}_{\mathrm{div}}&=\frac{1}{3}\sum_{i<j}|\cos(\hat e_i,\hat e_j)|.
\end{aligned}
\end{equation}
where $\hat e_0$ and $\hat e_i$ are normalized pooled outputs of the shared and private experts, respectively, and $\mu_0$ is the momentum-updated shared prototype. The diversity term averages pairwise cosine similarity across the three private experts.
Combining these terms yields the PI-MoE objective:
\begin{equation}
\begin{aligned}
\mathcal{L}_{\mathrm{MoE}}={}&0.1\mathcal{L}_{\mathrm{mod}}+0.05\mathcal{L}_{\mathrm{route}}\\
&+0.05(\mathcal{L}_{\mathrm{shared}}+\mathcal{L}_{\mathrm{div}})+10^{-4}\operatorname{mean}|\Delta F|.
\end{aligned}
\end{equation}
where $\mathcal{L}_{\mathrm{MoE}}$ jointly optimizes modality-aware expert fusion and regularizes the resulting feature update. $F$ is the input visual feature, and $\Delta F$ is the weighted residual produced by the shared and modality-specific experts; adding $\alpha\Delta F$ to $F$ yields the adapted feature $F^a$. The mean absolute residual over valid visual tokens and channels limits the update magnitude and encourages sparse adaptation.

\subsection{Cross-Description Target Memory}
\label{sec:memory}
\begin{figure}[!htbp]
    \centering
    \includegraphics[width=\linewidth]{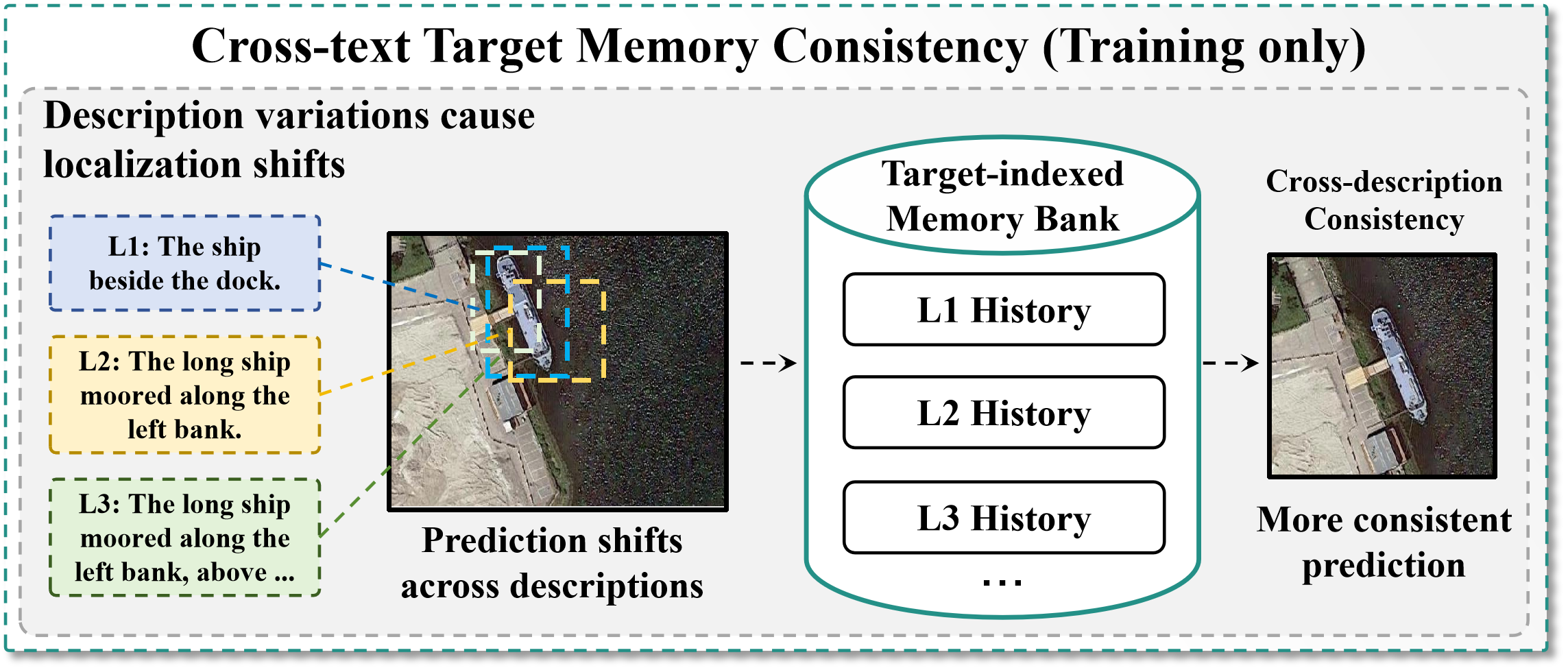}
    \caption{Framework of cross-description target memory.}
    \label{fig:target_memory}
\end{figure}

Descriptions at different levels refer to the same target, but changes in wording can shift the predicted box and selected query.
Independent detection supervision does not explicitly require these predictions to agree, and query indices cannot reliably identify the same target across descriptions.
As illustrated in Fig.~\ref{fig:target_memory}, we use annotated target identity to retrieve historical predictions from other description levels and constrain the current prediction against these references.

\noindent\textbf{Target-indexed records.}
We cycle through L1, L2, and L3 across iterations, use one level for the entire batch, and store detached historical predictions in a target-indexed memory.
Hungarian matching associates each annotated target with a non-denoising query.
For each match, we store a detached record $r=(b,q,c,u)$.
The memory key consists of image/sample identity, annotated target index, and description level, independently of the selected query index.

\noindent\textbf{Cross-description references.}
For the current description level, we average the available records from other levels of the same target.
We average boxes and scores directly and normalize query and text vectors before averaging.
Cross-description distance and memory loss are formulated as:
\begin{equation}
 \begin{aligned}
 \mathcal{D}(r,\bar r)={}&0.1\operatorname{SL1}(b,\bar b)
 +0.1[1-\operatorname{GIoU}(b,\bar b)]\\
 &+0.05[1-\cos(q,\bar q)]
 +0.05\operatorname{SL1}(c,\bar c),\\
 \mathcal{L}_{\mathrm{mem}}={}&\mathcal{D}(r,\bar r)
 +0.05[1-\cos(u,\bar u)].
 \end{aligned}
 \label{eq:memory}
\end{equation}
where $b$ is the normalized center/size box, $q$ the final decoder query, $c$ the mean sigmoid score over positive text tokens, and $u$ the mean projected embedding over valid text tokens. Barred variables are detached cross-description references. $\operatorname{SL1}$ is mean Smooth-L1 loss, $\cos$ is cosine similarity, and GIoU is computed after converting boxes to corner coordinates.
We average the losses over targets with available references and set them to zero when no references exist.
After computing the consistency loss, we update the current level's record with momentum 0.9.

\subsection{Text-Protected Feature Perturbation}
\label{sec:perturbation}
\begin{figure}[!htbp]
    \centering
    \includegraphics[width=0.96\linewidth]{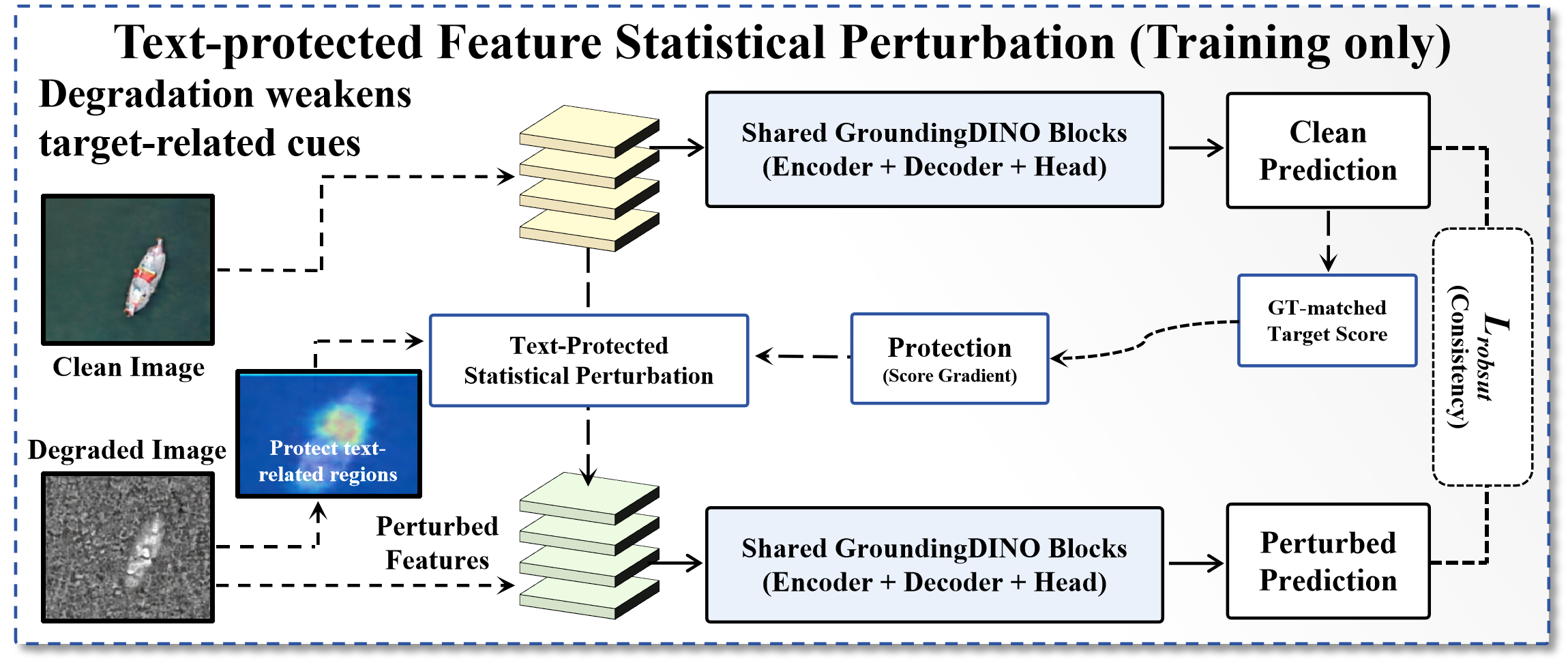}
    \caption{Framework of text-protected statistical perturbation.}
    \label{fig:feature_perturbation}
\end{figure}

Training on clean images alone does not expose the model to the degraded conditions used in testing.
Feature-statistic perturbations create additional feature views, but indiscriminate shifts can alter cues used to associate a description with its target.
As illustrated in Fig.~\ref{fig:feature_perturbation}, we attenuate perturbations at locations with large text-conditioned score gradients and penalize disagreement with the clean prediction.

\noindent\textbf{Statistical perturbation.}
We perturb the statistics of $F^a$ after modality adaptation.
For each image, scale, and channel, we apply statistical perturbation as follows:
\begin{equation}
 \mathcal{S}(F^a;d_\mu,d_\sigma)
 =\sigma e^{d_\sigma}\odot\frac{F^a-\mu}{\sigma}
 +\mu+\sigma\odot d_\mu.
 \label{eq:statshift}
\end{equation}
where $\mu$ and $\sigma$ are the mean and standard deviation over valid spatial tokens, with $10^{-6}$ added to the variance. $d_\mu$ shifts the mean in units of $\sigma$, and $d_\sigma$ shifts the log standard deviation; both are broadcast over spatial tokens. Starting from zero offsets, a clean forward pass computes the inner detection objective $\mathcal{L}_{\mathrm{det}}^c$, where superscript $c$ denotes the clean branch.
We then take one signed ascent step, $d_\mu=0.1\operatorname{sign}(\nabla_{d_\mu}\mathcal{L}_{\mathrm{det}}^c)$ and $d_\sigma=0.1\operatorname{sign}(\nabla_{d_\sigma}\mathcal{L}_{\mathrm{det}}^c)$, and detach the offsets.

\noindent\textbf{Text-conditioned protection.}
Unconstrained statistical shifts can suppress features needed to identify the target.
Text-conditioned protection then produces the weights and perturbed feature:
\begin{equation}
 \begin{aligned}
 v_n&=\frac{1}{C}\sum_{k=1}^{C}\left|\frac{\partial\bar c^c}{\partial F^a_{nk}}\right|,
 \qquad P_n=1-0.6\operatorname{MM}(v)_n,\\
 F^p_n&=F^a_n+P_n\bigl[\mathcal{S}(F^a;d_\mu,d_\sigma)_n-F^a_n\bigr].
 \end{aligned}
 \label{eq:protection}
\end{equation}
where $n$ and $k$ index visual tokens and channels, respectively; $\bar c^c$ is the mean score of matched targets in the clean branch, $v_n$ measures text-score sensitivity, $P_n$ controls the retained perturbation, and $F^p$ is the perturbed feature. $\operatorname{MM}$ min--max normalizes valid tokens per image across scales.
Since $P_n\in[0.4,1]$, locations with larger text-conditioned score gradients receive smaller perturbations.
We detach both the offsets and protection weights and leave padded tokens unchanged.

\noindent\textbf{Consistency across views.}
The perturbed features pass through the same feature enhancer, query selection, decoder, and head, using the same description.
For targets matched in both views, cross-view consistency is computed as:
\begin{equation}
\begin{aligned}
\mathcal{L}_{\mathrm{rob}}={}&0.1\operatorname{SL1}(b^p,\operatorname{sg}(b^c))
+0.1[1-\operatorname{GIoU}(b^p,\operatorname{sg}(b^c))]\\
&+0.05[1-\cos(q^p,\operatorname{sg}(q^c))]
+0.05\operatorname{SL1}(c^p,\operatorname{sg}(c^c)).
\end{aligned}
\label{eq:rob}
\end{equation}
where $b$, $q$, and $c$ denote the predicted box, decoder query, and mean positive-token score, respectively; superscripts $c,p$ indicate clean and perturbed branches, and $\operatorname{sg}$ stops gradients through the clean reference.
We average this loss over targets matched in both branches.

\subsection{Overall Loss Function}
\label{sec:training}
The training objective combines modality adaptation with consistency across descriptions and feature views: PI-MoE adapts visual representations, while memory and perturbation losses penalize prediction discrepancies.
The complete training objective combines the losses as follows:
\begin{equation}
 \begin{aligned}
 \mathcal{L}={}&(1-z)(\mathcal{L}_{\mathrm{det}}^c+\mathcal{L}_{\mathrm{mem}}^c)\\
 &+z(\mathcal{L}_{\mathrm{det}}^p+\mathcal{L}_{\mathrm{mem}}^p
 +\mathcal{L}_{\mathrm{rob}})+\mathcal{L}_{\mathrm{MoE}}.
 \end{aligned}
\end{equation}
where $z\in\{0,1\}$ activates perturbation; $c/p$ denote clean/perturbed branches. $\mathcal{L}_{\mathrm{mem}}$, $\mathcal{L}_{\mathrm{rob}}$, and $\mathcal{L}_{\mathrm{MoE}}$ denote cross-description, cross-view, and PI-MoE losses. $\mathcal{L}_{\mathrm{det}}$ includes token classification, box regression, auxiliary, and denoising losses.

\section{Experiments}
\label{sec:experiments}
\subsection{Experimental Details}
\label{sec:experimental_details}
TriS-RSVG combines optical ship images from OPT-RSVG~\cite{lpva2024} and additional annotated detection data, SAR ship images from SARVG~\cite{vgrss2025} and SARDet~\cite{sardet2024}, and infrared images from ISDD~\cite{kcpnet2023} and SDSS~\cite{smpisd2025}. Qwen-VL-Plus generates L1--L3 descriptions from target boxes and metadata, followed by rule-based cleaning; all levels share the target box.
The training, validation, and test splits contain 33,660/171,916, 4,283/20,097, and 4,832/15,593 images/instances, respectively. Training uses clean images; testing covers $3\times3\times4=36$ settings across three modalities, three description levels, and four conditions per modality (clean and three degradations; see supplementary material). We evaluate Top-1 predictions using mIoU (mean intersection over union) and Pr50 (percentage with IoU $\geq0.5$), averaging each metric equally over the 36 settings.
Experiments use one RTX 4080 GPU, $512\times512$ inputs, and an effective batch size of 12. The GroundingDINO learning rate decreases from $2\times10^{-5}$ to $2\times10^{-7}$ during training.
\begin{table*}[h]
\centering
\caption{Comparison of StableVG with state-of-the-art methods on TriS-RSVG (Pr50, \%, $\uparrow$). Degraded averages three modality-specific degradations. Bold marks the best Pr50 within each adaptation regime.}
\label{tab:main_comparison}
\label{tab:main_comparison_clean}
\label{tab:main_comparison_degraded}
\fontsize{6.3}{7.3}\selectfont
\setlength{\tabcolsep}{0.25pt}
\renewcommand{\arraystretch}{1.15}
\begin{tabular}{ll*{18}{c}@{\hspace{2pt}}cc}
\toprule
\rowcolor{tableHeader}
& & \multicolumn{9}{c}{\textcolor{tableAccent}{\textbf{Clean}}} & \multicolumn{9}{c}{\textcolor{tableAccent}{\textbf{Degraded}}} & \multicolumn{2}{c}{\textcolor{tableAccent}{\textbf{Complexity}}} \\
\cmidrule(lr){3-11}\cmidrule(lr){12-20}\cmidrule(lr){21-22}
& & \multicolumn{3}{c}{Optical} & \multicolumn{3}{c}{SAR} & \multicolumn{3}{c}{Infrared} & \multicolumn{3}{c}{Optical} & \multicolumn{3}{c}{SAR} & \multicolumn{3}{c}{Infrared} & \multirow{2}{*}[-2pt]{Params (M) $\downarrow$} & \multirow{2}{*}[-2pt]{GFLOPs $\downarrow$} \\
\cmidrule(lr){3-5}\cmidrule(lr){6-8}\cmidrule(lr){9-11}\cmidrule(lr){12-14}\cmidrule(lr){15-17}\cmidrule(lr){18-20}
Method & Years & L1 & L2 & L3 & L1 & L2 & L3 & L1 & L2 & L3 & L1 & L2 & L3 & L1 & L2 & L3 & L1 & L2 & L3 & & \\
\midrule
\rowcolor{tableGroup}
\multicolumn{22}{l}{\textit{Zero-shot}} \\
GLIP~\cite{glip2022} & 2022 & 9.25 & 8.87 & 9.02 & 14.29 & 15.64 & 7.59 & 2.14 & 2.14 & 1.76 & 9.25 & 9.09 & 8.90 & 13.91 & 13.53 & 7.30 & 1.30 & 1.46 & 1.11 & 231.76 & 352.36 \\
OWLv2-base~\cite{owlv22023} & 2023 & \textbf{10.47} & 7.89 & 6.50 & \textbf{24.14} & \textbf{29.71} & \textbf{26.72} & \textbf{11.29} & \textbf{10.95} & \textbf{8.67} & 5.71 & 4.15 & 3.38 & 14.25 & \textbf{21.77} & \textbf{19.89} & \textbf{5.52} & \textbf{5.56} & \textbf{3.94} & 154.97 & 1115.05 \\
GroundingDINO~\cite{groundingdino2024} & 2024 & 10.08 & 9.91 & 7.77 & 15.71 & 16.27 & 11.58 & 6.76 & 5.57 & 2.48 & \textbf{10.04} & \textbf{9.84} & 8.07 & \textbf{15.12} & 14.43 & 10.83 & 5.02 & 3.41 & 1.83 & 173.52 & 226.66 \\
MM-GroundingDINO~\cite{mmgroundingdino2024} & 2024 & 10.30 & \textbf{10.15} & \textbf{9.52} & 17.03 & 13.88 & 18.79 & 3.14 & 1.95 & 1.24 & 9.90 & 9.72 & \textbf{9.18} & 13.27 & 13.67 & 17.42 & 3.32 & 2.29 & 1.89 & 172.98 & 226.66 \\
YOLO-World-v2-S~\cite{yoloworld2024} & 2024 & 4.38 & 3.53 & 3.43 & 5.89 & 7.84 & 5.85 & 1.71 & 1.10 & 0.90 & 4.54 & 3.80 & 3.69 & 3.72 & 5.08 & 3.37 & 1.29 & 1.21 & 1.25 & 76.19 & 22.06 \\
Florence-2-base~\cite{florence22024} & 2024 & 7.77 & 7.96 & 8.29 & 10.70 & 6.89 & 10.58 & 2.05 & 1.71 & 1.86 & 7.27 & 7.58 & 7.91 & 6.88 & 3.26 & 7.05 & 0.22 & 0.29 & 0.79 & 231.41 & 452.34 \\
\midrule
\rowcolor{tableGroup}
\multicolumn{22}{l}{\textit{Parameter-efficient adaptation}} \\
Head tuning & -- & 13.99 & 13.30 & 11.72 & 46.81 & 46.93 & 43.63 & 26.67 & 24.52 & 22.19 & 12.98 & 12.47 & 11.07 & 38.05 & 40.06 & 36.86 & 24.43 & 23.05 & 22.49 & 172.98 & 226.66 \\
LoRA~\cite{lora2022} & 2022 & 16.75 & 16.66 & 12.84 & 65.60 & 69.25 & 61.35 & 35.10 & 44.71 & 30.95 & 16.46 & 16.74 & 12.77 & 55.31 & 59.37 & 52.70 & 32.02 & 40.25 & 28.75 & 173.27 & 226.67 \\
KRAdapter~\cite{kradapter2025} & 2025 & 19.47 & 19.66 & 16.93 & 61.00 & 60.81 & 56.22 & 32.14 & 32.00 & 24.43 & 15.72 & 18.66 & 16.33 & 34.51 & 47.22 & 47.84 & 31.83 & 34.89 & 26.48 & 174.01 & 227.00 \\
MatryoshkaLoRA~\cite{matryoshkalora2026} & 2026 & 19.27 & 19.38 & 14.96 & 61.82 & 62.83 & 57.19 & 32.10 & 32.57 & 22.81 & 15.42 & 18.30 & 14.61 & 34.32 & 47.85 & 49.44 & 30.52 & 34.57 & 26.46 & 173.27 & 227.22 \\
\rowcolor{tableOurs}
\textcolor{tableAccent}{\textbf{\method (GroundingDINO)}} & -- & \textbf{29.11} & \textbf{26.86} & \textbf{23.87} & \textbf{77.12} & \textbf{77.18} & \textbf{71.77} & \textbf{66.71} & \textbf{67.52} & \textbf{58.76} & \textbf{27.76} & \textbf{25.91} & \textbf{23.16} & \textbf{67.84} & \textbf{67.80} & \textbf{62.81} & \textbf{58.03} & \textbf{58.65} & \textbf{50.70} & \raisebox{.5ex}{\raisebox{-.5\height}{\shortstack{173.44\\(+0.27\%)}}} & \raisebox{.5ex}{\raisebox{-.5\height}{\shortstack{227.51\\(+0.37\%)}}} \\
\midrule
\rowcolor{tableGroup}
\multicolumn{22}{l}{\textit{Full / backbone fine-tuning}} \\
TransVG~\cite{transvg2021} & 2021 & 26.53 & 25.21 & 22.96 & 77.81 & 77.15 & 73.75 & 53.57 & 52.48 & 49.38 & 25.00 & 23.61 & 21.40 & 62.50 & 61.86 & 59.16 & 41.21 & 40.32 & 37.98 & 149.71 & 59.52 \\
LQVG~\cite{lqvg2024} & 2024 & 23.83 & 21.71 & 18.09 & 80.77 & 80.08 & \textbf{76.80} & 73.29 & \textbf{72.90} & \textbf{64.38} & 21.33 & 19.65 & 16.42 & 66.67 & 65.76 & \textbf{62.02} & 58.71 & 57.92 & 50.98 & 166.38 & 109.48 \\
CSDNet~\cite{csd2025} & 2025 & 27.83 & 26.83 & 23.97 & 79.19 & 78.91 & 75.10 & 67.62 & 66.76 & 61.00 & 25.91 & 24.94 & 22.48 & 65.00 & 64.74 & 61.29 & 51.60 & 51.24 & 46.56 & 153.79 & 55.55 \\
OTA-Det-L~\cite{otadet2026} & 2026 & 39.77 & 33.46 & 30.11 & 80.67 & 79.04 & 73.47 & 69.38 & 67.14 & 59.81 & 35.94 & 31.09 & 27.72 & 65.54 & 63.82 & 58.48 & 60.65 & 57.40 & 49.67 & 316.65 & 93.17 \\
\rowcolor{tableOurs}
\textcolor{tableAccent}{\textbf{\method (OTA-Det-L)}} & -- & \textbf{41.74} & \textbf{35.96} & \textbf{32.42} & \textbf{82.22} & \textbf{80.64} & 75.51 & \textbf{73.38} & 70.14 & 62.29 & \textbf{38.75} & \textbf{33.97} & \textbf{30.66} & \textbf{67.56} & \textbf{66.00} & 61.41 & \textbf{63.49} & \textbf{60.94} & \textbf{53.46} & \raisebox{.5ex}{\raisebox{-.5\height}{\shortstack{317.14\\(+0.16\%)}}} & \raisebox{.5ex}{\raisebox{-.5\height}{\shortstack{93.92\\(+0.80\%)}}} \\
\bottomrule
\end{tabular}

\end{table*}

\subsection{Comparison with Baselines}
\label{sec:comparison_experiments}
Table~\ref{tab:main_comparison} compares 16 configurations across zero-shot inference, parameter-efficient adaptation, and full or backbone fine-tuning.
On GroundingDINO, \method achieves 41.69\% overall mIoU and 50.75\% Pr50, exceeding LoRA by 11.43 and 14.74 percentage points, respectively.
The mIoU gains are 12.23 points on clean images and 11.16 points on degraded images, indicating improvements in both settings.
\method outperforms the evaluated parameter-efficient baselines.
We further evaluate StableVG on OTA-Det-L to examine whether its benefits extend to a different grounding architecture with backbone adaptation.
The OTA-based \method configuration achieves 44.64\% overall mIoU and 55.08\% Pr50.
OTA-Det-L achieves 41.93\% and 52.33\%, giving gains of 2.71 and 2.76 percentage points, respectively.

\begin{figure*}[!t]
    \centering
    \includegraphics[width=0.95\textwidth]{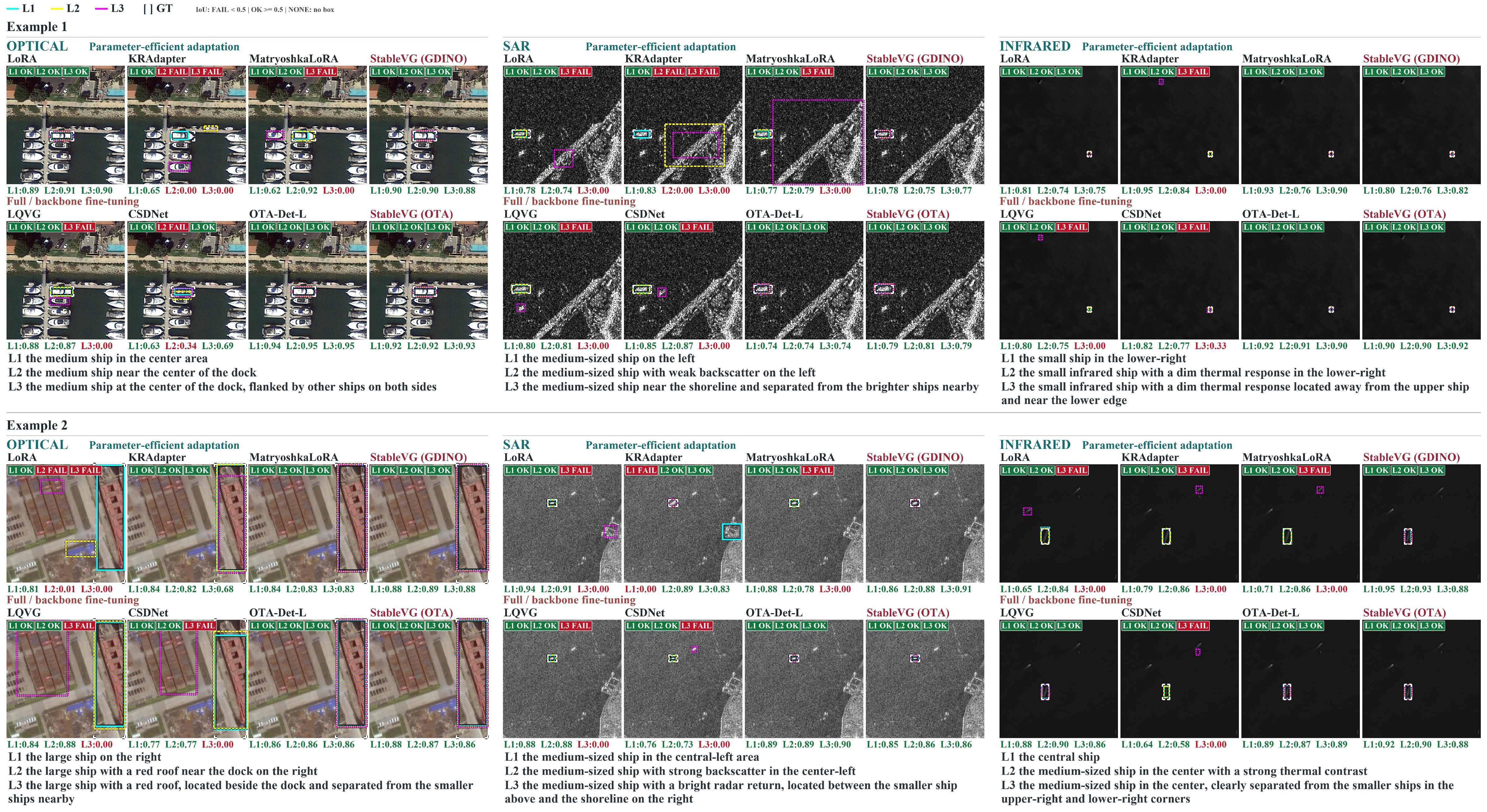}
    \caption{Qualitative comparison of two examples per modality with L1--L3 descriptions. Columns show optical, SAR, and infrared imagery; rows show the two examples. Within each example, upper and lower method rows compare parameter-efficient adaptation and full or backbone fine-tuning, respectively. Cyan solid, yellow dashed, and magenta dotted boxes indicate L1--L3 predictions; white corners mark ground truth. OK, FAIL, and NONE indicate IoU $\geq0.5$, IoU $<0.5$, and no prediction.}
    \label{fig:qualitative_comparison}
\end{figure*}

Figure~\ref{fig:qualitative_comparison} compares two examples per modality spanning optical, SAR, and infrared imagery, with L1--L3 predictions overlaid for each target.
The upper and lower method rows within each modality show parameter-efficient adaptation and full or backbone fine-tuning, respectively.
The optical cases test whether added dock, shoreline, and neighboring-ship relations preserve the selected instance; several competing methods instead switch ships or shift their boxes as the description changes.
In SAR, longer descriptions combine backscatter attributes with relative position, and some methods move from the target to another bright return or shoreline structure.
The infrared cases similarly expose confusion between small, dim targets and nearby brighter ships when attributes and relations are introduced.

\begin{fullfigure}[!tp]
    \centering
    \includegraphics[width=0.86\textwidth]{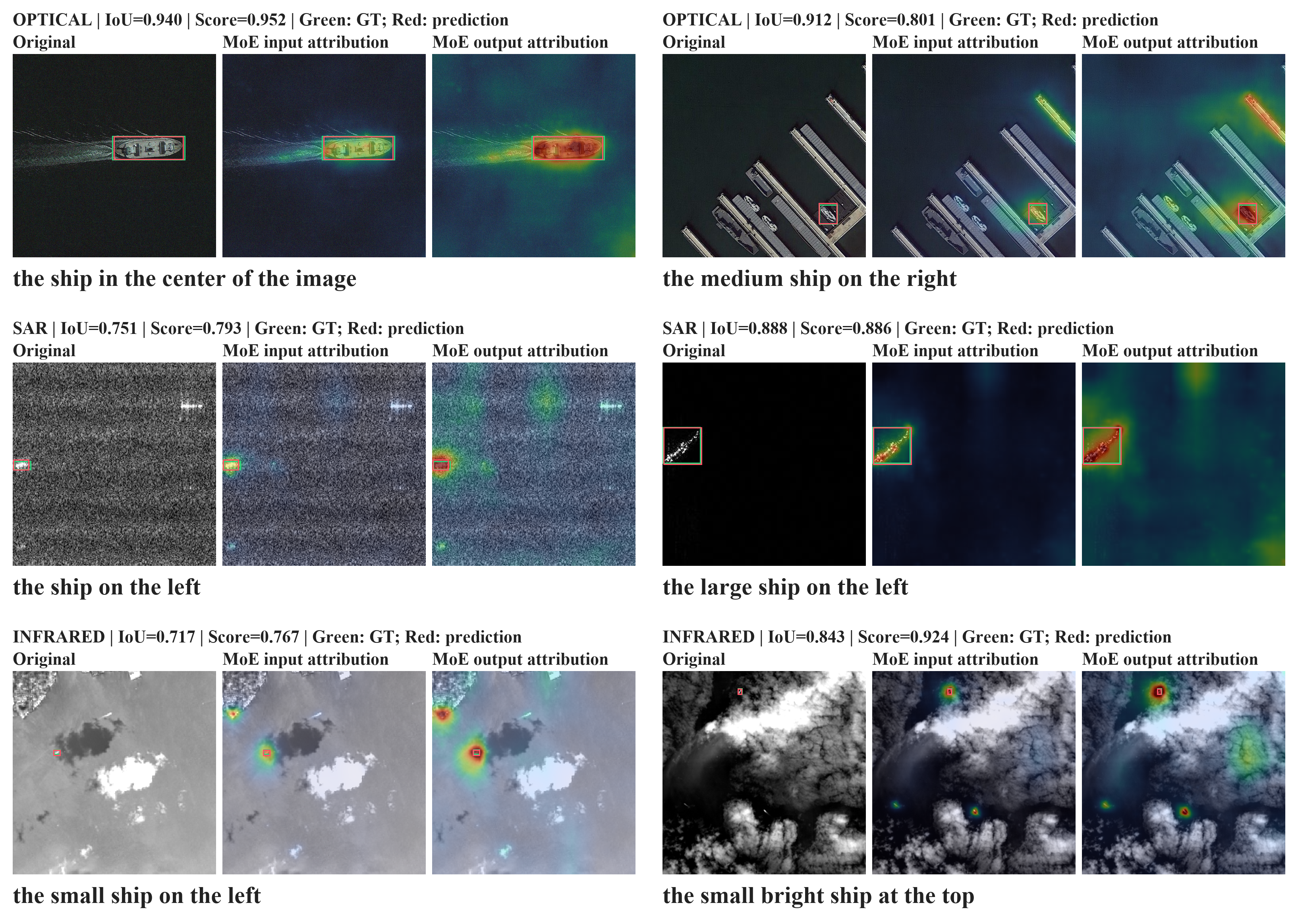}
    \caption{Feature attribution before and after the PI-MoE. Rows show optical, SAR, and infrared examples. Green and red boxes mark ground truth and predictions.}
    \label{fig:moe_attribution}
\end{fullfigure}

\begin{fullfigure}[!tp]
    \centering
    \includegraphics[width=\textwidth]{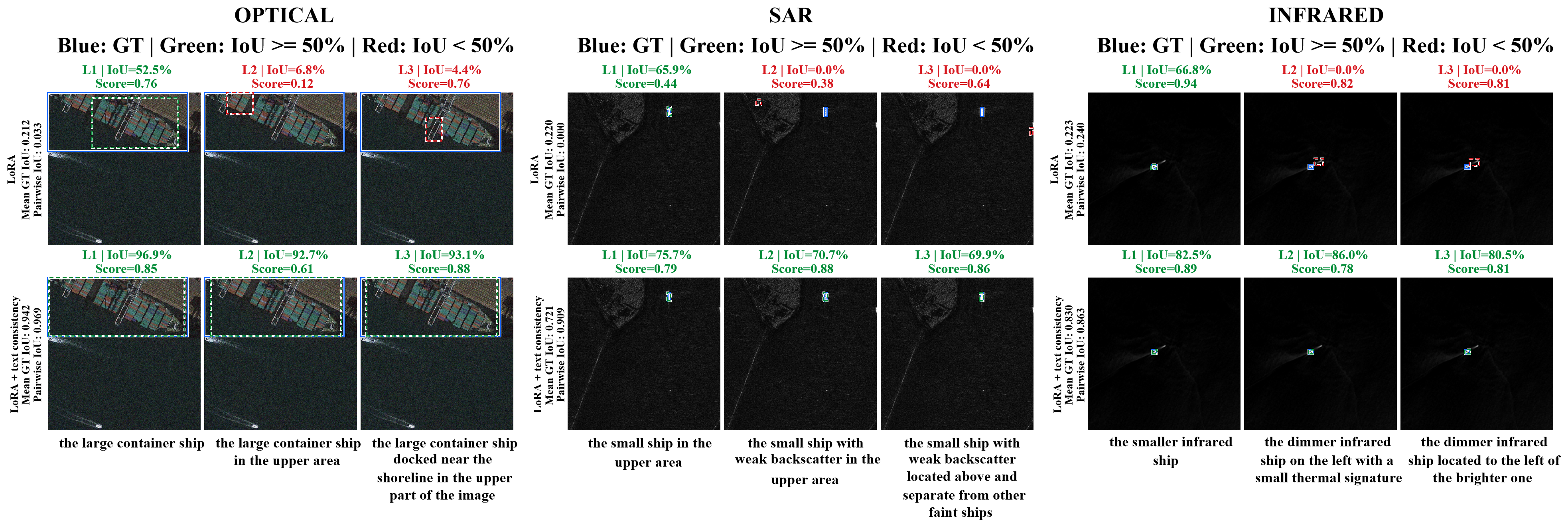}
    \caption{Effect of multi-level text consistency. Upper and lower rows within each example show LoRA and LoRA with text consistency. Blue boxes mark ground truth; green and red predictions indicate IoU $\geq0.5$ and $<0.5$.}
    \label{fig:multilevel_text_consistency}
\end{fullfigure}

\begin{fullfigure}[!t]
    \centering
    \includegraphics[width=0.90\textwidth]{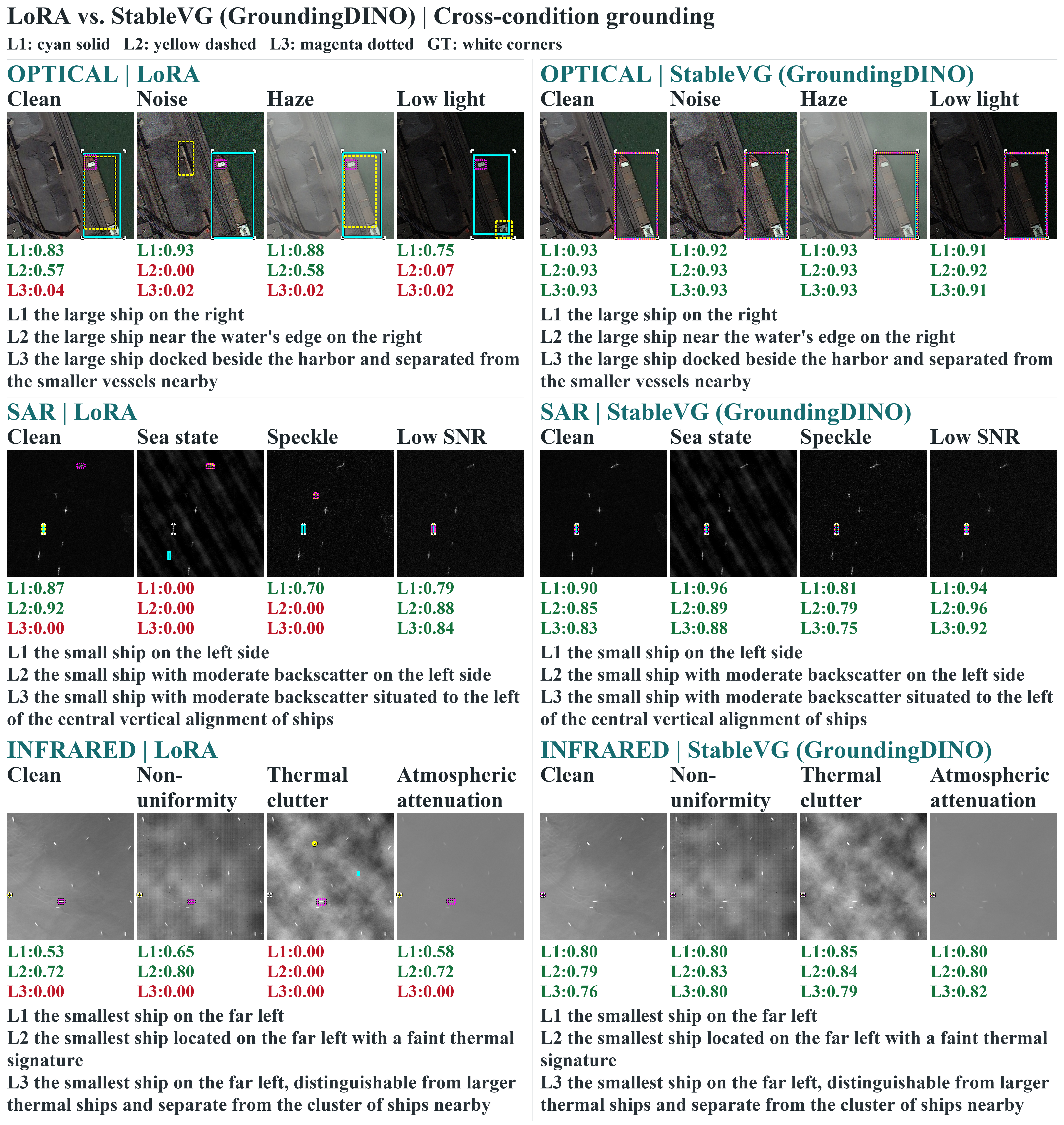}
    \caption{Grounding stability across conditions: LoRA (left) and StableVG on GroundingDINO (right). Rows show three modalities under clean and degraded conditions. Green and red IoUs indicate success and failure.}
    \label{fig:text_protected_robustness}
\end{fullfigure}

\subsection{Ablation Studies}
Table~\ref{tab:progressive_ablation} measures the contribution of each StableVG component in successive GroundingDINO configurations.
Starting from LoRA at 30.26\% mIoU, adding cross-description consistency (CTC), PI-MoE, and text-protected perturbation (TP) raises mIoU to 34.87\%, 39.01\%, and 41.69\%, respectively.
Overall Pr50 increases from 36.01\% to 50.75\% across the same configurations.
\label{sec:ablation_studies}
\begin{table}[!htbp]
\centering
\caption{Component ablation of StableVG on GroundingDINO (\%, $\uparrow$). CTC: cross-description consistency; TP: text-protected perturbation. Modality and overall metrics average 12 and 36 settings. $\dagger$ denotes the complete model.}
\label{tab:progressive_ablation}
\small
\setlength{\tabcolsep}{3pt}
\renewcommand{\arraystretch}{1.1}
\begin{tabular*}{0.80\textwidth}{@{\extracolsep{\fill}}cccccrrrrr@{}}
\toprule
\multicolumn{4}{c}{Components} & \multicolumn{3}{c}{Pr50 by modality} & \multicolumn{2}{c}{Overall} \\
\cmidrule(lr){1-4}\cmidrule(lr){5-7}\cmidrule(lr){8-9}
LoRA & CTC & PI-MoE & TP & Optical & SAR & Infrared & mIoU & Pr50 \\
\midrule
$\checkmark$ & -- & -- & -- & 15.35 & 58.20 & 34.48 & 30.26 & 36.01 \\
$\checkmark$ & $\checkmark$ & -- & -- & 19.33 & 61.00 & 46.44 & 34.87 & 42.26 \\
$\checkmark$ & $\checkmark$ & $\checkmark$ & -- & 24.09 & 65.84 & 52.02 & 39.01 & 47.32 \\
$\checkmark$ & $\checkmark$ & $\checkmark$ & $\checkmark^{\dagger}$ & \textbf{25.86} & \textbf{68.45} & \textbf{57.93} & \textbf{41.69} & \textbf{50.75} \\
\bottomrule
\end{tabular*}
\end{table}

\subsection{Qualitative Analysis of Grounding Stability}
\label{sec:qualitative_stability}

\noindent\textbf{PI-MoE feature attribution.}
We inspect input and output attribution maps to compare their visual emphasis on targets and background regions in each modality.
Figure~\ref{fig:moe_attribution} compares feature attribution at the input and output of the PI-MoE using two examples per modality.

For optical imagery, the output maps place stronger visual emphasis on the referred ship's extent, including its hull and nearby structural context.
For SAR, regions containing the target's bright return appear more prominent in the output maps.
For infrared, the small referred targets remain highlighted within weak thermal evidence and broad background variation.

\noindent\textbf{Multi-level text consistency.}
We compare predictions with and without text consistency to examine whether target-indexed references reduce localization drift as descriptions become more detailed.
Figure~\ref{fig:multilevel_text_consistency} compares LoRA with LoRA plus text consistency on one target per modality, holding the image and target box fixed while enriching the description from L1 to L3.

LoRA succeeds at L1 in all three displayed examples but fails at L2 and L3, indicating that additional attributes and relations can change the selected instance instead of refining its localization.
For the optical target, its IoU drops from 52.5\% at L1 to 6.8\% and 4.4\%, whereas text consistency maintains 96.9\%, 92.7\%, and 93.1\% across the three levels.
For the SAR and infrared targets, LoRA's L2 and L3 IoUs are zero; the text-consistency configuration retains IoUs of at least 69.9\% and 80.5\%, respectively, across all levels.

\noindent\textbf{Text-protected perturbation and cross-condition stability.}
We examine cross-condition predictions to assess whether the complete model preserves target identity when visual degradations and description changes occur together.
Figure~\ref{fig:text_protected_robustness} compares LoRA and StableVG on GroundingDINO for the same targets and L1--L3 descriptions under clean imagery and three degradations per modality.

For the optical target, LoRA retains L1 localization but its L2 IoU falls to 0.00 under noise and 0.07 under low light; L3 fails in all four conditions.
StableVG maintains IoUs of 0.91--0.93 across all optical conditions and levels.
For SAR, sea-state clutter causes all three LoRA predictions to miss the target, while speckle disrupts L2 and L3; StableVG retains IoUs of at least 0.75 across the displayed SAR settings.
For infrared, LoRA misses the target at every description level under thermal clutter and at L3 in all conditions, whereas StableVG retains IoUs of 0.76--0.85 throughout.

\FloatBarrier
\section{Conclusion}
\label{sec:conclusion}
This work addresses the instability of language--target correspondence in remote sensing visual grounding when imaging modalities provide different visual cues, descriptions become more detailed, and image degradation weakens target evidence.
StableVG tackles these challenges jointly: PI-MoE combines shared and modality-specific features, target-indexed memory links predictions for the same target across L1--L3 descriptions, and text-protected perturbation constrains localization under feature changes.
With 1.54 million trainable parameters, StableVG on GroundingDINO achieves 41.69\% mIoU and 50.75\% Pr50 averaged over TriS-RSVG, improving mIoU by 11.43 percentage points over LoRA.
On OTA-Det-L, it reaches 55.08\% Pr50, 2.76 points above the baseline.
These results demonstrate improved localization on the evaluated clean and degraded ship imagery.

\section*{LLM Usage Statement}
We used Qwen-VL-Plus to generate candidate English referring expressions at three description levels (L1--L3) for TriS-RSVG, using target-marked images and target metadata as input.
The generated descriptions underwent rule-based cleaning and manual checks for target correspondence, uniqueness, and attribute and relation correctness.
Target bounding boxes were obtained from the source annotations rather than generated by the model.
We also used OpenAI Codex to assist with wording and clarity improvements in the manuscript. All revisions were reviewed by the authors.
The authors are responsible for the resulting dataset and all content of this paper.

{\small\bibliographystyle{ieeenat_fullname}\bibliography{main}}

@inproceedings{sun2022rsvg,
  title = {{Visual Grounding in Remote Sensing Images}},
  author = {Sun, Yuxi and Feng, Shanshan and Li, Xutao and Ye, Yunming and Kang, Jian and Huang, Xu},
  year = {2022},
  doi = {10.1145/3503161.3548316},
  url = {https://doi.org/10.1145/3503161.3548316},
  booktitle = {Proceedings of the 30th ACM International Conference on Multimedia},
  pages = {404-412},
}

@article{zhan2023rsvg,
  title = {{RSVG: Exploring Data and Models for Visual Grounding on Remote Sensing Data}},
  author = {Zhan, Yang and Xiong, Zhitong and Yuan, Yuan},
  year = {2023},
  doi = {10.1109/tgrs.2023.3250471},
  url = {https://doi.org/10.1109/tgrs.2023.3250471},
  journal = {IEEE Transactions on Geoscience and Remote Sensing},
  volume = {61},
  pages = {1-13},
}

@article{review2025,
  title = {{A Review of Visual Grounding on Remote Sensing Images}},
  author = {Wang, Ziyan and Liu, Lei and Wan, Gang and Zhang, Wei and Zhong, Binjian and Chang, Haiyang and Li, Xinyi and Liu, Xiaoxuan and Sun, Guangde},
  year = {2025},
  doi = {10.3390/electronics14142815},
  url = {https://doi.org/10.3390/electronics14142815},
  journal = {Electronics},
  volume = {14},
  number = {14},
  pages = {2815},
}

@article{efficientdino2025,
  title = {{Efficient Grounding DINO: Efficient Cross-Modality Fusion and Efficient Label Assignment for Visual Grounding in Remote Sensing}},
  author = {Hu, Zibo and Gao, Kun and Zhang, Xiaodian and Yang, Zhijia and Cai, Mingfeng and Zhu, Zhenyu and Li, Wei},
  year = {2025},
  doi = {10.1109/tgrs.2025.3536015},
  url = {https://doi.org/10.1109/tgrs.2025.3536015},
  journal = {IEEE Transactions on Geoscience and Remote Sensing},
  volume = {63},
  pages = {1-14},
}

@article{vgrss2025,
  title = {{VGRSS: Datasets and Models for Visual Grounding in Remote Sensing Ship Images}},
  author = {Chen, Yaxiong and Zhan, Liwen and Zhao, Yichen and Xiong, Shengwu and Lu, Xiaoqiang},
  year = {2025},
  doi = {10.1109/tgrs.2025.3562717},
  url = {https://doi.org/10.1109/tgrs.2025.3562717},
  journal = {IEEE Transactions on Geoscience and Remote Sensing},
  volume = {63},
  pages = {1-11},
}

@inproceedings{lgformer2025,
  title = {{Language-Guided Hybrid Representation Learning for Visual Grounding on Remote Sensing Images}},
  author = {Liu, Biao and Liu, Xu and Li, Lingling and Jiao, Licheng and Liu, Fang and Sun, Xinyu and Huang, Youlin},
  year = {2025},
  doi = {10.24963/ijcai.2025/174},
  url = {https://doi.org/10.24963/ijcai.2025/174},
  booktitle = {Proceedings of the Thirty-Fourth International Joint Conference on Artificial Intelligence},
  pages = {1557-1566},
}

@inproceedings{adaptground2025,
  title = {{Efficient Adaptation for Remote Sensing Visual Grounding}},
  author = {Moughnieh, Hasan and Chalhoub, Mohamad and Nasrallah, Hasan and Nattero, Cristiano and Campanella, Paolo and Nico, Giovanni and Ghandour, Ali J.},
  year = {2025},
  doi = {10.1109/igarss55030.2025.11243354},
  url = {https://doi.org/10.1109/igarss55030.2025.11243354},
  booktitle = {IGARSS 2025 - 2025 IEEE International Geoscience and Remote Sensing Symposium},
  pages = {1079-1083},
}

@article{transferclip2025,
  title = {{Transferring CLIP for visual grounding in remote sensing images}},
  author = {Liang, Linlin and Quan, Yizhuo and Wang, Chengbo and Chang, Yuanfei and Qiao, Yanyou},
  year = {2025},
  doi = {10.1080/17538947.2025.2512059},
  url = {https://doi.org/10.1080/17538947.2025.2512059},
  journal = {International Journal of Digital Earth},
  volume = {18},
  number = {1},
  eid = {2512059},
}

@article{direction2025,
  title = {{Directional-Semantic-Enhanced Visual Grounding for Remote Sensing Images}},
  author = {Guo, Hu and Sun, Bin and Li, Shutao and Lei, Chenglong and Li, Xiliang and Tan, Mingkui},
  year = {2025},
  doi = {10.1109/tgrs.2025.3587426},
  url = {https://doi.org/10.1109/tgrs.2025.3587426},
  journal = {IEEE Transactions on Geoscience and Remote Sensing},
  volume = {63},
  pages = {1-14},
}

@article{modalityguide2025,
  title = {{Improving visual grounding in remote sensing images with adaptive modality guidance}},
  author = {Choudhury, Shabnam and Kurkure, Pratham and Banerjee, Biplab},
  year = {2025},
  doi = {10.1016/j.isprsjprs.2025.02.031},
  url = {https://doi.org/10.1016/j.isprsjprs.2025.02.031},
  journal = {ISPRS Journal of Photogrammetry and Remote Sensing},
  volume = {224},
  pages = {42-58},
}

@article{csd2025,
  title = {{Context-driven and sparse decoding for Remote Sensing Visual Grounding}},
  author = {Zhao, Yichen and Chen, Yaxiong and Yao, Ruilin and Xiong, Shengwu and Lu, Xiaoqiang},
  year = {2025},
  doi = {10.1016/j.inffus.2025.103296},
  url = {https://doi.org/10.1016/j.inffus.2025.103296},
  journal = {Information Fusion},
  volume = {123},
  pages = {103296},
  eid = {103296},
}

@article{hierattention2025,
  title = {{Cascaded Hierarchical Attention with Adaptive Fusion for Visual Grounding in Remote Sensing}},
  author = {Zhu, Huming and Gao, Tianqi and Li, Zhixian and Chen, Zhipeng and Li, Qiuming and Miao, Kongmiao and Hou, Biao and Jiao, Licheng},
  year = {2025},
  doi = {10.3390/rs17172930},
  url = {https://doi.org/10.3390/rs17172930},
  journal = {Remote Sensing},
  volume = {17},
  number = {17},
  pages = {2930},
}

@article{tvimfan2025,
  title = {{TVI-MFAN: A Text--Visual Interaction Multilevel Feature Alignment Network for Visual Grounding in Remote Sensing}},
  author = {Chi, Hao and Qin, Weiwei and Chen, Xingyu and Guo, Wenxin and An, Baiwei},
  year = {2025},
  doi = {10.3390/rs17172993},
  url = {https://doi.org/10.3390/rs17172993},
  journal = {Remote Sensing},
  volume = {17},
  number = {17},
  pages = {2993},
}

@article{textinjected2026,
  title = {{Text-Injected Discriminative Model for Remote Sensing Visual Grounding}},
  author = {Hu, Minhan and Yang, Keke and Li, Jing},
  year = {2026},
  doi = {10.3390/rs18010161},
  url = {https://doi.org/10.3390/rs18010161},
  journal = {Remote Sensing},
  volume = {18},
  number = {1},
  pages = {161},
}

@inproceedings{composed2026,
  title = {{Composed Visual Grounding in Remote Sensing Images}},
  author = {Sun, Yuxi and Jia, Sen and Xu, Meng and Zhang, Baoquan and Kang, Jian},
  year = {2026},
  doi = {10.1109/icassp55912.2026.11464212},
  url = {https://doi.org/10.1109/icassp55912.2026.11464212},
  booktitle = {ICASSP 2026 - 2026 IEEE International Conference on Acoustics, Speech and Signal Processing (ICASSP)},
  pages = {12672-12676},
}

@article{vispro2026,
  title = {{VisproVG: Confidence-Aware Visual Prompting for Remote Sensing Visual Grounding}},
  author = {Zhang, Xiaowen and Jiao, Licheng and Li, Lingling and Sun, Long and Liu, Xu and Liu, Fang and Wang, Mengjia and Ma, Wenping and Wu, Yuan},
  year = {2026},
  doi = {10.1109/tgrs.2026.3698863},
  url = {https://doi.org/10.1109/tgrs.2026.3698863},
  journal = {IEEE Transactions on Geoscience and Remote Sensing},
  volume = {64},
  pages = {4410414-4410414},
}

@article{causal2026,
  title = {{Causal Prior-Driven Visual Grounding for Remote Sensing}},
  author = {Wang, Yuhan and Li, Lingling and Liu, Xu and Jiao, Licheng and Lu, Xiaoqiang and Liu, Fang and Ma, Wenping},
  year = {2026},
  doi = {10.1109/tgrs.2026.3703028},
  url = {https://doi.org/10.1109/tgrs.2026.3703028},
  journal = {IEEE Transactions on Geoscience and Remote Sensing},
  volume = {64},
  pages = {4503815-4503815},
}

@article{deepgrounder2026,
  title = {{DeepGrounder: Generalized Reasoning for MLLM-Based Remote Sensing Visual Grounding}},
  author = {Zhang, Jiafan and Chen, Keyan and Liu, Chenyang and Lin, Baihong and Zou, Zhengxia and Shi, Zhenwei},
  year = {2026},
  doi = {10.1109/tgrs.2026.3697769},
  url = {https://doi.org/10.1109/tgrs.2026.3697769},
  journal = {IEEE Transactions on Geoscience and Remote Sensing},
  volume = {64},
  pages = {5624617-5624617},
}

@article{dynamicrefine2026,
  title = {{Accurate and Robust: Dynamic Image Refinement for Remote Sensing Visual Grounding}},
  author = {Zhang, Xiaowen and Li, Lingling and Sun, Long and Jiao, Licheng and Liu, Xu and Liu, Fang and Ma, Wenping and Yang, Shuyuan},
  year = {2026},
  doi = {10.1109/tmm.2026.3700769},
  url = {https://doi.org/10.1109/tmm.2026.3700769},
  journal = {IEEE Transactions on Multimedia},
  pages = {1-13},
}

@article{hiermod2026,
  title = {{Hierarchical Feature-Modulated Transformer With Introspective Interactions for Visual Grounding in Remote Sensing Images}},
  author = {Li, Yongfeng and Wei, Ying and Zhang, Jiapeng and Liu, Jiaming},
  year = {2026},
  doi = {10.1109/tgrs.2026.3670171},
  url = {https://doi.org/10.1109/tgrs.2026.3670171},
  journal = {IEEE Transactions on Geoscience and Remote Sensing},
  volume = {64},
  pages = {1-15},
}

@article{zeroov2026,
  title = {{RSVG-ZeroOV: Exploring a Training-Free Framework for Zero-Shot Open-Vocabulary Visual Grounding in Remote Sensing Images}},
  author = {Li, Ke and Wang, Di and Wang, Ting and Dong, Fuyu and Zhang, Yiming and Zhang, Luyao and Wang, Xiangyu and Li, Shaofeng and Wang, Quan},
  year = {2026},
  doi = {10.1609/aaai.v40i8.37555},
  url = {https://doi.org/10.1609/aaai.v40i8.37555},
  journal = {Proceedings of the AAAI Conference on Artificial Intelligence},
  volume = {40},
  number = {8},
  pages = {6288-6296},
}

@InProceedings{spmtrack2025,
    author    = {Cai, Wenrui and Liu, Qingjie and Wang, Yunhong},
    title     = {{SPMTrack: Spatio-Temporal Parameter-Efficient Fine-Tuning with Mixture of Experts for Scalable Visual Tracking}},
    booktitle = {{Proceedings of the IEEE/CVF Conference on Computer Vision and Pattern Recognition (CVPR)}},
    month     = {June},
    year      = {2025},
    pages     = {16871-16881}
}

@InProceedings{discovla2025,
    author    = {Shen, Leqi and Gong, Guoqiang and Hao, Tianxiang and He, Tao and Zhang, Yifeng and Liu, Pengzhang and Zhao, Sicheng and Han, Jungong and Ding, Guiguang},
    title     = {{DiscoVLA: Discrepancy Reduction in Vision, Language, and Alignment for Parameter-Efficient Video-Text Retrieval}},
    booktitle = {{Proceedings of the IEEE/CVF Conference on Computer Vision and Pattern Recognition (CVPR)}},
    month     = {June},
    year      = {2025},
    pages     = {19702-19712}
}

@InProceedings{nightadapter2025,
    author    = {Bi, Qi and Yi, Jingjun and Huang, Huimin and Zheng, Hao and Zhan, Haolan and Huang, Yawen and Li, Yuexiang and Wu, Xian and Zheng, Yefeng},
    title     = {{NightAdapter: Learning a Frequency Adapter for Generalizable Night-time Scene Segmentation}},
    booktitle = {{Proceedings of the IEEE/CVF Conference on Computer Vision and Pattern Recognition (CVPR)}},
    month     = {June},
    year      = {2025},
    pages     = {23838-23849}
}

@InProceedings{skysenseo2025,
    author    = {Zhu, Qi and Lao, Jiangwei and Ji, Deyi and Luo, Junwei and Wu, Kang and Zhang, Yingying and Ru, Lixiang and Wang, Jian and Chen, Jingdong and Yang, Ming and Liu, Dong and Zhao, Feng},
    title     = {{SkySense-O: Towards Open-World Remote Sensing Interpretation with Vision-Centric Visual-Language Modeling}},
    booktitle = {{Proceedings of the IEEE/CVF Conference on Computer Vision and Pattern Recognition (CVPR)}},
    month     = {June},
    year      = {2025},
    pages     = {14733-14744}
}

@InProceedings{kradapter2025,
    author    = {Albert, Paul and Zhang, Frederic Z. and Saratchandran, Hemanth and van den Hengel, Anton and Abbasnejad, Ehsan},
    title     = {{Towards Higher Effective Rank in Parameter-Efficient Fine-tuning using Khatri-Rao Product}},
    booktitle = {{Proceedings of the IEEE/CVF International Conference on Computer Vision (ICCV)}},
    month     = {October},
    year      = {2025},
    pages     = {1292-1302}
}

@InProceedings{geoadapt2025,
    author    = {Thoreau, Romain and Marsocci, Valerio and Derksen, Dawa},
    title     = {{Parameter-Efficient Adaptation of Geospatial Foundation Models through Embedding Deflection}},
    booktitle = {{Proceedings of the IEEE/CVF International Conference on Computer Vision (ICCV)}},
    month     = {October},
    year      = {2025},
    pages     = {9594-9604}
}

@InProceedings{adadcp2025,
    author    = {Bi, Qi and Shen, Yixian and Yi, Jingjun and Xia, Gui-Song},
    title     = {{AdaDCP: Learning an Adapter with Discrete Cosine Prior for Clear-to-Adverse Domain Generalization}},
    booktitle = {{Proceedings of the IEEE/CVF International Conference on Computer Vision (ICCV)}},
    month     = {October},
    year      = {2025},
    pages     = {12997-13008}
}

@InProceedings{hcpl2025,
    author    = {Zheng, Hao and Yang, Shunzhi and He, Zhuoxin and Yang, Jinfeng and Huang, Zhenhua},
    title     = {{Hierarchical Cross-modal Prompt Learning for Vision-Language Models}},
    booktitle = {{Proceedings of the IEEE/CVF International Conference on Computer Vision (ICCV)}},
    month     = {October},
    year      = {2025},
    pages     = {1891-1901}
}

@InProceedings{localized2025,
    author    = {Jiao, Pengkun and Zhu, Bin and Chen, Jingjing and Ngo, Chong-Wah and Jiang, Yu-Gang},
    title     = {{From Holistic to Localized: Local Enhanced Adapters for Efficient Visual Instruction Fine-Tuning}},
    booktitle = {{Proceedings of the IEEE/CVF International Conference on Computer Vision (ICCV)}},
    month     = {October},
    year      = {2025},
    pages     = {2728-2737}
}

@InProceedings{capt2026,
    author    = {Shao, Maoyuan and Gao, Yutong and Huang, Xinyang and Sun, Lijuan and Nan, Guoshun and Zhu, Chuang},
    title     = {{CAPT: Confusion-Aware Prompt Tuning for Reducing Vision-Language Misalignment}},
    booktitle = {{Proceedings of the IEEE/CVF Conference on Computer Vision and Pattern Recognition (CVPR)}},
    month     = {June},
    year      = {2026},
    pages     = {3154-3164}
}

@InProceedings{s2ft2026,
    author    = {Zhang, Baoquan and Yu, Zhehao and Zhang, Lisai and Lin, Kenghong and Chen, Tianran and Sun, Yuxi and Ye, Yunming and He, Yao},
    title     = {{S2FT: Parameter-Efficient Fine-Tuning in Sparse Spectrum Domain}},
    booktitle = {{Proceedings of the IEEE/CVF Conference on Computer Vision and Pattern Recognition (CVPR)}},
    month     = {June},
    year      = {2026},
    pages     = {20191-20201}
}

@InProceedings{imod2026,
    author    = {Zhang, Mingfang and Wang, Yunhong and Wang, Lu and Chen, Jiaxin},
    title     = {{Parameter-Efficient Adaptation for MLLMs via Implicit Modality Decomposition}},
    booktitle = {{Proceedings of the IEEE/CVF Conference on Computer Vision and Pattern Recognition (CVPR)}},
    month     = {June},
    year      = {2026},
    pages     = {37745-37755}
}

@InProceedings{cfipt2026,
    author    = {Ji, Jinheng and Qu, Jiahui and Dong, Wenqian and Li, Yunsong},
    title     = {{CF-IPT: Cross-Modal Fusion Interactive Prompt Tuning of Vision-Language Pre-Trained Model for Multisource Remote Sensing Data Classification}},
    booktitle = {{Proceedings of the IEEE/CVF Conference on Computer Vision and Pattern Recognition (CVPR)}},
    month     = {June},
    year      = {2026},
    pages     = {23021-23030}
}

@InProceedings{semaug2026,
    author    = {Cao, Weihao and Wang, Runqi and Duan, Xiaoyue and Zhang, Jinchao and Yang, Ang and Jing, Liping},
    title     = {{Parameter-Efficient Semantic Augmentation for Enhancing Open-Vocabulary Object Detection}},
    booktitle = {{Proceedings of the IEEE/CVF Conference on Computer Vision and Pattern Recognition (CVPR)}},
    month     = {June},
    year      = {2026},
    pages     = {20367-20376}
}

@InProceedings{transvg2021,
    author    = {Deng, Jiajun and Yang, Zhengyuan and Chen, Tianlang and Zhou, Wengang and Li, Houqiang},
    title     = {{TransVG: End-to-End Visual Grounding With Transformers}},
    booktitle = {{Proceedings of the IEEE/CVF International Conference on Computer Vision (ICCV)}},
    month     = {October},
    year      = {2021},
    pages     = {1769-1779}
}

@InProceedings{maple2023,
    author    = {Khattak, Muhammad Uzair and Rasheed, Hanoona and Maaz, Muhammad and Khan, Salman and Khan, Fahad Shahbaz},
    title     = {{MaPLe: Multi-Modal Prompt Learning}},
    booktitle = {{Proceedings of the IEEE/CVF Conference on Computer Vision and Pattern Recognition (CVPR)}},
    month     = {June},
    year      = {2023},
    pages     = {19113-19122}
}

@InProceedings{houlsby2019,
  title = 	 {Parameter-Efficient Transfer Learning for {NLP}},
  author =       {Houlsby, Neil and Giurgiu, Andrei and Jastrzebski, Stanislaw and Morrone, Bruna and De Laroussilhe, Quentin and Gesmundo, Andrea and Attariyan, Mona and Gelly, Sylvain},
  booktitle = 	 {Proceedings of the 36th International Conference on Machine Learning},
  pages = 	 {2790--2799},
  year = 	 {2019},
  editor = 	 {Chaudhuri, Kamalika and Salakhutdinov, Ruslan},
  volume = 	 {97},
  series = 	 {Proceedings of Machine Learning Research},
  month = 	 {09--15 Jun},
  publisher =    {PMLR},
  url = 	 {https://proceedings.mlr.press/v97/houlsby19a.html}
}

@misc{lora2022,
  title = {{LoRA: Low-Rank Adaptation of Large Language Models}},
  author = {Hu, Edward J. and Shen, Yelong and Wallis, Phillip and Allen-Zhu, Zeyuan and Li, Yuanzhi and Wang, Shean and Wang, Lu and Chen, Weizhu},
  year = {2021},
  eprint = {2106.09685},
  archivePrefix = {arXiv},
  url = {https://arxiv.org/abs/2106.09685}
}

@misc{vpt2022,
  title = {{Visual Prompt Tuning}},
  author = {Jia, Menglin and Tang, Luming and Chen, Bor-Chun and Cardie, Claire and Belongie, Serge and Hariharan, Bharath and Lim, Ser-Nam},
  year = {2022},
  eprint = {2203.12119},
  archivePrefix = {arXiv},
  url = {https://arxiv.org/abs/2203.12119}
}

@misc{adaptformer2022,
  title = {{AdaptFormer: Adapting Vision Transformers for Scalable Visual Recognition}},
  author = {Chen, Shoufa and Ge, Chongjian and Tong, Zhan and Wang, Jiangliu and Song, Yibing and Wang, Jue and Luo, Ping},
  year = {2022},
  eprint = {2205.13535},
  archivePrefix = {arXiv},
  url = {https://arxiv.org/abs/2205.13535}
}

@inproceedings{groundingdino2024,
  title = {{Grounding DINO: Marrying DINO with Grounded Pre-training for Open-Set Object Detection}},
  author = {Liu, Shilong and Zeng, Zhaoyang and Ren, Tianhe and Li, Feng and Zhang, Hao and Yang, Jie and Jiang, Qing and Li, Chunyuan and Yang, Jianwei and Su, Hang and Zhu, Jun and Zhang, Lei},
  year = {2024},
  doi = {10.1007/978-3-031-72970-6_3},
  url = {https://doi.org/10.1007/978-3-031-72970-6_3},
  booktitle = {Computer Vision -- ECCV 2024},
  pages = {38-55},
}

@inproceedings{glip2022,
      title={Grounded Language-Image Pre-training},
      author={Liunian Harold Li and Pengchuan Zhang and Haotian Zhang and Jianwei Yang and Chunyuan Li and Yiwu Zhong and Lijuan Wang and Lu Yuan and Lei Zhang and Jenq-Neng Hwang and Kai-Wei Chang and Jianfeng Gao},
      year={2022},
      booktitle={Proceedings of the IEEE/CVF Conference on Computer Vision and Pattern Recognition},
}

@inproceedings{yoloworld2024,
  title={YOLO-World: Real-Time Open-Vocabulary Object Detection},
  author={Cheng, Tianheng and Song, Lin and Ge, Yixiao and Liu, Wenyu and Wang, Xinggang and Shan, Ying},
  booktitle={Proceedings of the IEEE/CVF Conference on Computer Vision and Pattern Recognition},
  year={2024}
}

@inproceedings{otadet2026,
  title={Open-Text Aerial Detection: A Unified Framework for Aerial Visual Grounding and Detection},
  author={Wei, Guoting and Yuan, Xia and Zhou, Yang and Jing, Haizhao and Liu, Yu and Qi, Xianbiao and Zhao, Chunxia and Zhang, Haokui and Xiao, Rong},
  booktitle={Proceedings of the International Conference on Machine Learning (ICML)},
  year={2026},
  eprint={2602.07827},
  archivePrefix={arXiv},
  primaryClass={cs.CV}
}

@misc{matryoshkalora2026,
      title={MatryoshkaLoRA: Learning Accurate Hierarchical Low-Rank Representations for LLM Fine-Tuning}, 
      author={Ionut-Vlad Modoranu and Mher Safaryan and Dan Alistarh},
      year={2026},
      eprint={2605.07850},
      archivePrefix={arXiv},
      primaryClass={cs.CL},
      url={https://arxiv.org/abs/2605.07850}, 
}

@article{mmgroundingdino2024,
  title={An Open and Comprehensive Pipeline for Unified Object Grounding and Detection},
  author={Zhao, Xiangyu and Chen, Yicheng and Xu, Shilin and Li, Xiangtai and Wang, Xinjiang and Li, Yining and Huang, Haian},
  journal={arXiv preprint arXiv:2401.02361},
  year={2024}
}

@inproceedings{owlv22023,
  title = {Scaling Open-Vocabulary Object Detection},
  author = {Minderer, Matthias and Gritsenko, Alexey and Houlsby, Neil},
  booktitle = {Advances in Neural Information Processing Systems},
  year = {2023},
  url = {https://arxiv.org/abs/2306.09683}
}

@inproceedings{florence22024,
  title = {Florence-2: Advancing a Unified Representation for a Variety of Vision Tasks},
  author = {Xiao, Bin and Wu, Haiping and Xu, Weijian and Dai, Xiyang and Hu, Houdong and Lu, Yumao and Zeng, Michael and Liu, Ce and Yuan, Lu},
  booktitle = {Proceedings of the IEEE/CVF Conference on Computer Vision and Pattern Recognition},
  year = {2024},
  url = {https://arxiv.org/abs/2311.06242}
}

@article{lqvg2024,
  title = {Language Query-Based Transformer With Multiscale Cross-Modal Alignment for Visual Grounding on Remote Sensing Images},
  author = {Lan, Meng and Rong, Fu and Jiao, Hongzan and Gao, Zhi and Zhang, Lefei},
  journal = {IEEE Transactions on Geoscience and Remote Sensing},
  year = {2024},
  volume = {62},
  pages = {1--13},
  doi = {10.1109/TGRS.2024.3407598}
}

@Article{wan2025collaboration,
    author = {Wan, Yu and Li, Jie and Lin, Liupeng and Yuan, Qiangqiang and Shen, Huanfeng},
    title = {Collaboration of Dehazing and Object Detection Tasks: A Multitask Learning Framework for Foggy Image},
    journal = {IEEE Transactions on Geoscience and Remote Sensing},
    volume = {63},
    pages = {1--13},
    year = {2025},
    doi = {10.1109/TGRS.2025.3548283}
}

@Article{lpva2024,
    author = {Li, Ke and Wang, Di and Xu, Haojie and Zhong, Haodi and Wang, Cong},
    title = {Language-Guided Progressive Attention for Visual Grounding in Remote Sensing Images},
    journal = {IEEE Transactions on Geoscience and Remote Sensing},
    volume = {62},
    pages = {1--13},
    year = {2024},
    doi = {10.1109/TGRS.2024.3423663},
}

@Article{kcpnet2023,
    author = {Han, Yaqi and Liao, Jingwen and Lu, Tianshu and Pu, Tian and Peng, Zhenming},
    title = {KCPNet: Knowledge-Driven Context Perception Networks for Ship Detection in Infrared Imagery},
    journal = {IEEE Transactions on Geoscience and Remote Sensing},
    volume = {61},
    pages = {1--19},
    year = {2023},
    doi = {10.1109/TGRS.2022.3233401},
}

@Article{smpisd2025,
    author = {Hu, Chen and Dong, Xiaogang and Huang, Yian and Wang, Lele and Xu, Liang and Pu, Tian and Peng, Zhenming},
    title = {SMPISD-MTPNet: Scene Semantic Prior-Assisted Infrared Ship Detection Using Multitask Perception Networks},
    journal = {IEEE Transactions on Geoscience and Remote Sensing},
    volume = {63},
    pages = {1--14},
    year = {2025},
    doi = {10.1109/TGRS.2024.3516879},
}

@InProceedings{sardet2024,
    title = {{SARDet-100K}: Towards Open-Source Benchmark and ToolKit for Large-Scale SAR Object Detection},
    author = {Li, Yuxuan and Li, Xiang and Li, Weijie and Hou, Qibin and Liu, Li and Cheng, Ming-Ming and Yang, Jian},
    booktitle = {Advances in Neural Information Processing Systems},
    year = {2024},
    url = {https://github.com/zcablii/SARDet_100K}
}

@article{zhang2026coreuir,
 author = {Zhang, Zaiyan and Yuan, Qiangqiang and Li, Jie and Lihe, Ziyang and Wan, Yu and Chen, Yuzeng and Su, Xin and Zhang, Liangpei},
 journal = {ISPRS Journal of Photogrammetry and Remote Sensing},
 year = {2026}, month = {10}, pages = {410--429}, publisher = {Elsevier},
 title = {{CoRE-UIR: Prior-guided common and residual experts for efficient all-in-one remote sensing image restoration}},
 volume = {240}
}

@article{zhang2026ecrformer,
 author = {Zhang, Zaiyan and Li, Jie and Liang, Yuanqi and Yan, Jining and Xiao, Yi and Su, Xin and Yuan, Qiangqiang},
 journal = {ISPRS Journal of Photogrammetry and Remote Sensing},
 year = {2026}, pages = {323--338}, publisher = {Elsevier},
 title = {{ECRformer: An efficient cloud removal Transformer with semantic-decoupled learning for multimodal satellite imagery}},
 volume = {237}
}

@article{zhang2025multi,
 author = {Zhang, Zaiyan and Yan, Jining and Liang, Yuanqi and Feng, Jiaxin and He, Haixu and Cao, Li},
 journal = {IEEE Transactions on Geoscience and Remote Sensing},
 year = {2025}, pages = {1--15},
 title = {{Multiscale Restoration of Missing Data in Optical Time-Series Images With Masked Spatial-Temporal Attention Network}},
 volume = {63}
}

@article{wan2026tdre,
 author = {Wan, Yu and Li, Jie and Lin, Liupeng and Lv, Zhaowen and Zhang, Zaiyan and Yuan, Qiangqiang and Shen, Huanfeng},
 journal = {ISPRS Journal of Photogrammetry and Remote Sensing},
 year = {2026}, pages = {1--18}, publisher = {Elsevier},
 title = {{Bridging the domain gap: A transferable dynamic routing enhancer for robust aerial detection under adverse weather}},
 volume = {242}
}

@article{yang2026iegc,
 title = {{IEGC-FSDN: Foggy Ship Detection Network with Integrating Edge and Global Constraints}},
 author = {Yang, Yi and Wan, Yu and Li, Jie and Lin, Liupeng and Zhang, Zaiyan},
 journal = {IEEE Signal Processing Letters}, year = {2026}, publisher = {IEEE}
}

@article{zhang2026skydet,
 title = {{SKYDET: An End-to-End Multi-Scale Attentive Detection Network from Foundation Models for Small Objects in Remote Sensing Images}},
 author = {Zhang, Yao and Guo, Wei and Xie, Boxiang and Lin, Lingfeng and Zhang, Jie and Yang, Hongwei and Meng, Yuke and Liu, Yi and Zhang, Wei},
 journal = {IEEE Transactions on Geoscience and Remote Sensing}, year = {2026}, publisher = {IEEE}
}

@inproceedings{luo2026cross,
 title = {{CROSS: Cascaded Distillation and Dual-Constraint Grounding for Remote Sensing Referring Segmentation}},
 booktitle = {Computer Vision -- ECCV 2026},
 author = {Luo, Tingzhang and Liu, Ruizhong and Liu, Yichao and Fan, Cheng and Liu, Yu and Guo, Jianyuan},
 editor = {Favaro, Paolo and Kukelova, Zuzana and Maki, Atsuto and Rohrbach, Anna and Schindler, Konrad and Tombari, Federico},
 year = {2026}, pages = {1--21}, publisher = {Springer Nature Switzerland}, address = {Cham}, isbn = {978-3-032-37435-6}
}

@article{liu2026geoseg,
 title = {{GeoSeg-OV: Bridging Geospatial Gaps with Structural Guidance for Open-Vocabulary Remote Sensing Segmentation}},
 author = {Liu, Ruizhong and Luo, Tingzhang and Zhang, Zaiyan and Chen, Jundong and Chen, Hongruixuan and Huang, Shaoguang and Zhang, Hongyan},
 journal = {arXiv preprint arXiv:2608.10426}, year = {2026}
}
\end{document}